\documentclass[journal]{IEEEtran}

\usepackage{amsmath,amsfonts,amssymb}
\usepackage{algorithmic}
\usepackage{algorithm}
\usepackage{array}
\usepackage{multirow}
\usepackage[caption=false,font=footnotesize]{subfig}
\usepackage{textcomp}
\usepackage{stfloats}
\usepackage{url}
\usepackage{verbatim}
\usepackage{graphicx}
\usepackage[nocompress]{cite}
\usepackage{booktabs}
\usepackage{pifont}
\usepackage[table]{xcolor}
\usepackage[hidelinks]{hyperref}

\newcommand{\SE}{\mathrm{SE}}
\newcommand{\SO}{\mathrm{SO}}
\newcommand{\Log}{\mathrm{Log}}
\newcommand{\NodeRef}{\ensuremath{\mathsf{Ref}}}
\newcommand{\NodeBase}{\ensuremath{\mathsf{Base}}}
\newcommand{\NodeMoving}{\ensuremath{\mathsf{Moving}}}
\newcommand{\NodeFixed}{\ensuremath{\mathsf{Fixed}}}

\begin{document}
\bstctlcite{IEEEtranBSTcontrol}

\title{AnyAmber++: Diffusion Filtering with Recurrent Conditioning\\for Versatile Anonymous Bearing and Range based Localization}

\author{Si~Wang, Yanjun~Cao, Haojian~Lu, Rong~Xiong, and~Yue~Wang%
\thanks{\textit{Corresponding author: Yue Wang.}}%
\thanks{Si Wang, Haojian Lu, Rong Xiong, and Yue Wang are with the Institute of Cyber-Systems and Control, Zhejiang University, Hangzhou, China (e-mail: ywang24@zju.edu.cn).}%
\thanks{Yanjun Cao is with the Huzhou Institute of Zhejiang University, Huzhou, China.}%
\thanks{Project page: \url{https://hiones.github.io/papers/anyamber-plusplus/}.}}
\markboth{AnyAmber++: Diffusion Filtering with Recurrent Conditioning}%
{Wang \MakeLowercase{\textit{et al.}}: AnyAmber++}

\maketitle

\begin{abstract}
Geometric ambiguity and unknown bearing associations make range-based localization difficult when initial poses are unavailable. We present AnyAmber++, a unified diffusion filter for prior-free single-robot absolute and multi-robot relative localization using ranges, odometry, and optional anonymous bearings. Conditional diffusion represents a non-Gaussian localization belief, while recurrent context retains evidence beyond the observation window to guide pose generation from noise. A typed temporal graph supports pre-training across configurations, coupling pose estimation with anonymous bearing association. Geometry-guided sampling promotes spatial and temporal consistency. Experiments in simulated and real-world scenes unseen during pre-training show that, after fine-tuning on one trajectory per target scene, AnyAmber++ achieves the lowest cross-task average root-mean-square position and rotation errors among the compared methods, including baselines initialized at ground truth. Separate zero-shot evaluations demonstrate localization without target-scene adaptation, and four simulated closed-loop tasks use a frozen pretrained estimator for goal regulation and cooperative motion.
\end{abstract}


\section{Introduction}

\IEEEPARstart{L}{ocalization} in GPS-denied environments employs various sensing modalities. Among them, ultra-wideband (UWB) ranges and visual bearings form a common and effective combination: UWB provides distance constraints, while visual bearings provide directional constraints~\cite{cao_single_anchor,omniswarm}. These complementary constraints provide a geometric basis for both single-robot absolute localization and multi-robot relative localization. A central challenge in both settings is global localization at startup or following tracking failure, when robot poses must be inferred without reliable initialization.

In this \emph{prior-free} setting, range constraints can leave geometric configurations underdetermined, while anonymous visual bearings introduce unknown associations between measurements and robots. These ambiguities induce a strongly \emph{non-Gaussian} posterior~\cite{wang_certifiable_mutual}. As the team grows, competing hypotheses must be resolved over a \emph{high-dimensional} joint state of robots and their mounted tags. Motion and accumulated observations can progressively distinguish these hypotheses, making temporal evidence essential for resolving ambiguity. Therefore, this online localization is formulated as \emph{Bayesian filtering} by recursively refining the belief over robot states as evidence accumulates.

\begin{figure*}[!t]
\centering
\includegraphics[width=\textwidth]{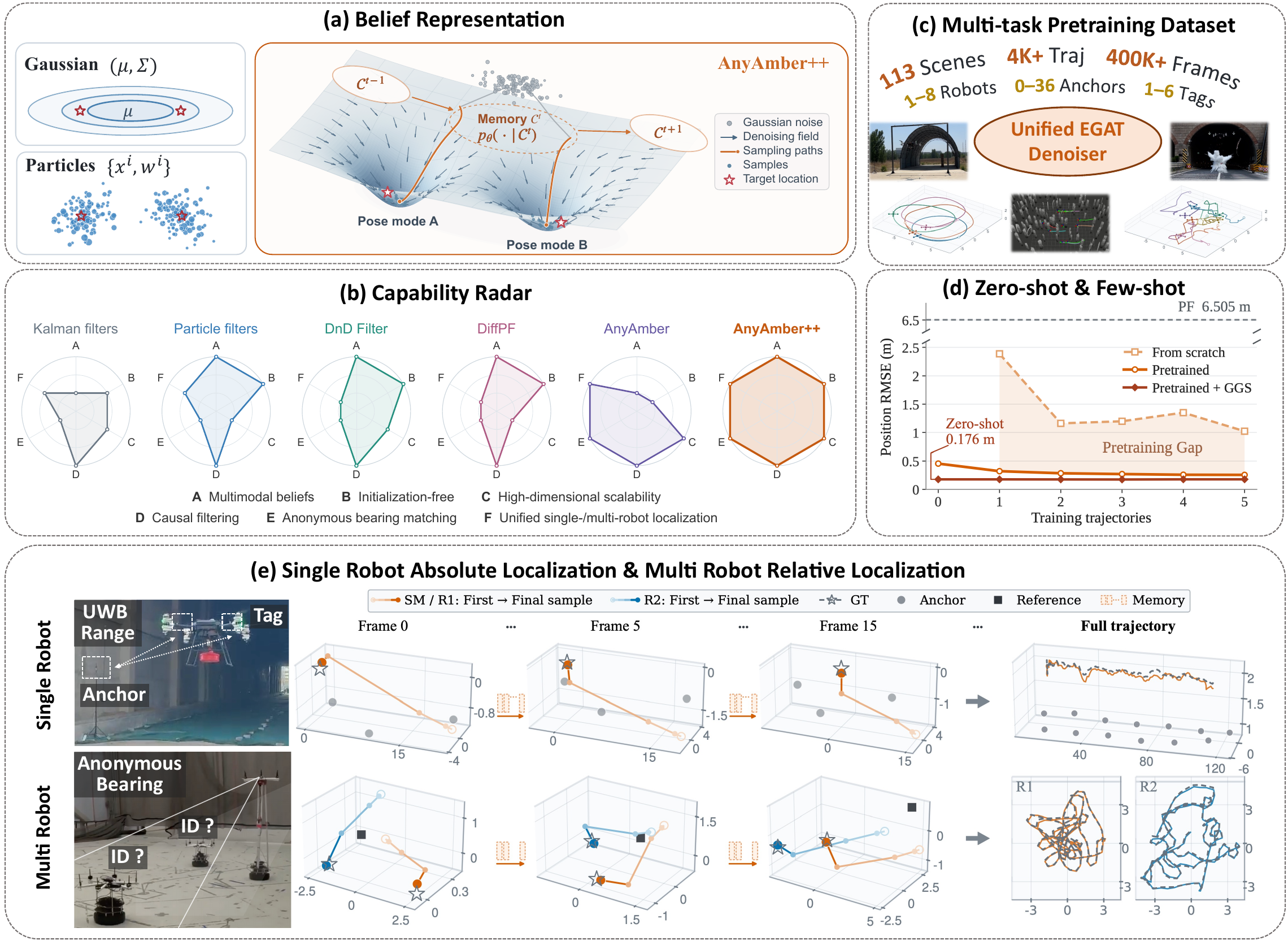}
\caption{Overview of AnyAmber++. (a) Gaussian, particle, and conditional-diffusion belief representations. (b) Qualitative comparison of online localization capabilities. The inner, middle, and outer rings indicate absent, partial, and supported capability. (c) Multi-task pre-training with a unified graph denoiser. (d) Zero-shot and few-shot adaptation. (e) Evolution of pose hypotheses and reconstructed trajectories for single-robot absolute and multi-robot relative localization.}
\label{fig:teaser}
\end{figure*}

Existing online estimators trade off belief expressiveness, initialization requirements, and computational cost. Extended and unscented Kalman filters (EKF and UKF) achieve efficient recursive estimation with a unimodal Gaussian approximation, but cannot represent distinct posterior modes. Particle filters relax this restriction by retaining multiple state hypotheses, but covering a high-dimensional joint state requires a large particle population, increasing the cost of each update~\cite{thrun_prob_robotics}. Local optimization depends on suitable initialization~\cite{barfoot_book}. AnyAmber provides a shared learned estimator for single- and multi-robot localization with anonymous bearing association, but relies on a pose prior and returns a single estimate~\cite{anyamber}. These limitations motivate prior-free inference with an expressive localization belief (Fig.~\ref{fig:teaser}(a)).

Conditional diffusion models provide such a representation by generating pose hypotheses through iterative, observation-conditioned denoising~\cite{ddpm,wan_dnd_filter}. This supports multimodal inference without requiring an accurate pose initialization. Online filtering additionally requires a representation that carries historical evidence across updates. DnD Filter propagates a single state estimate through a transition model and fuses the resulting prediction with observation features to condition its diffusion update~\cite{wan_dnd_filter}. DiffPF instead propagates multiple state hypotheses as particles and generates equally weighted posterior samples through conditional diffusion~\cite{wan_diffpf}. Its particle budget couples posterior coverage to computational and memory costs, particularly for high-dimensional joint robot states. These trade-offs motivate a compact representation of historical evidence that supports multimodal pose inference across successive updates (Fig.~\ref{fig:teaser}(b)).


Our central insight is to treat \emph{conditional diffusion as the belief itself}, rather than as a sampler attached to a filtering state. Since diffusion noise carries no observation history, we encode accumulated evidence in a recurrent context that is propagated across updates to condition pose generation. This formulation combines a compact representation of temporal history with the multimodal expressiveness of conditional diffusion.

In this paper, we introduce AnyAmber++, a generalist diffusion filter with recurrent conditioning for absolute and relative localization using UWB ranges and optional anonymous visual bearings. A typed temporal graph accommodates heterogeneous measurements and robot configurations through shared geometric relations. Its recurrent denoiser combines bidirectional message passing within the observation window with recurrent memory across windows, jointly predicting poses, uncertainties, and anonymous bearing associations. Geometric guidance refines the generated states through range, bearing, extrinsic, and odometry consistency. The common representation enables cross-dataset pre-training and scene-specific post-training, providing a reusable estimator for zero-shot localization and adaptation with limited target-scene data. This training strategy follows the pre-training and adaptation paradigm of \emph{foundation models} in natural language processing and computer vision.

We evaluate AnyAmber++ across simulated and real-world single- and multi-robot settings with varied tag configurations in scenes unseen during pre-training. Comparisons and ablations examine prior-free pose recovery, anonymous bearing association, and the complementary roles of observation windows, recurrent memory, and geometry-guided sampling. Separate studies assess zero-shot localization and data-efficient adaptation. Four simulated closed-loop tasks further demonstrate localization feedback for goal regulation and sustained cooperative control using the pretrained estimator without task-specific fine-tuning. Our contributions are:
\begin{itemize}
    \item \textbf{AnyAmber++.} A generalist framework for prior-free single-robot absolute and multi-robot relative localization, with a unified graph architecture for pre-training across tasks and heterogeneous sensing configurations.
    \item \textbf{Diffusion filtering with recurrent conditioning.} A formulation that propagates historical evidence through a recurrent context and expresses multimodal beliefs through conditional diffusion for online localization.
    \item \textbf{Data-efficient adaptation and closed-loop validation.} With fine-tuning on one trajectory per target scene, AnyAmber++ achieves the lowest cross-task average position and rotation RMSE in the main benchmark without external pose initialization. Separate studies demonstrate zero-shot localization, reduced adaptation data requirements, and localization feedback for four simulated control tasks without task-specific fine-tuning.
\end{itemize}
\section{Related Work}

\subsection{Bayesian Filtering for Robot Localization}

Gaussian filters enable efficient recursive sensor fusion~\cite{thrun_prob_robotics}, as in single-anchor UWB--inertial tracking where motion complements sparse distance constraints~\cite{cao_single_anchor}. KalmanNet adapts recursive estimation to partially known dynamics by learning Kalman gains from recurrent features~\cite{revach_kalmannet}. However, these compact Gaussian beliefs and point-estimate outputs offer limited explicit representation of competing geometric configurations.

Particle filters retain alternative configurations through sampled beliefs, with differentiable particle filters and PF-net learning motion and measurement models within this recursion~\cite{jonschkowski_dpf,karkus_pfnet}. PF-net demonstrates global localization from broad initial distributions, with recovery depending on particle coverage. For anonymous measurements, Franchi et al.\ combine registration with particle filtering~\cite{franchi_anonymous_filter}, and Stegagno et al.\ recover identities and unscaled configurations before estimating scale through motion-driven filtering~\cite{stegagno_anonymous_bearing}. Both reduce sampling cost through per-robot filter banks that approximate joint dependencies, exposing a trade-off among hypothesis coverage, cross-robot dependence, and recursive cost.

\subsection{Optimization and Learning-Assisted Geometric Estimation}

Temporal constraints support geometric estimation through incremental smoothing in iSAM2~\cite{isam2} and continuous-time spline fitting for asynchronous UWB--inertial fusion~\cite{li_continuous_uwb}. For robot teams, Omni-Swarm combines visual, inertial, ranging, and map constraints for initialization and tracking~\cite{omniswarm}. Relative pose constraints are further strengthened by multi-tag geometry with altitude and attitude priors in MURP~\cite{murp} and stereo UWB arrays supplying range and bearing measurements for inertial-aided localization~\cite{zhao_stereo_uwb}. Sparse ranges or uncertain bearing associations can still leave several joint configurations plausible across successive updates.

To address initialization sensitivity, CORA combines semidefinite relaxation and Riemannian optimization for range-aided SLAM~\cite{papalia_cora}, and Wang et al.\ jointly recover relative transformations and correspondences between anonymous bearing sequences and odometry trajectories~\cite{wang_certifiable_mutual}. Although tight relaxations certify optimality for the geometric objective, observations can still support several configurations, motivating the maintenance of unresolved hypotheses as further evidence arrives.

NRIO addresses sensor errors by fusing learned ranging features with inertial predictions and least-squares estimates~\cite{nrio}. For anonymous observations, Mr.\ Virgil learns pose-conditioned bearing associations and uncertainty for differentiable pose-graph optimization~\cite{mr_virgil}, and AnyAmber extends learned tracking across robot and sensing configurations~\cite{anyamber}. Because both association pipelines use pose priors, correspondence quality depends on the current pose estimate, motivating joint inference over uncertain pose and association hypotheses during prior-free recovery.

\subsection{Diffusion-Based Filtering and State Estimation}

Building on expressive diffusion models~\cite{ddpm}, Diffusion Posterior Sampling applies measurement-gradient corrections to noisy inverse problems~\cite{dps}. PoseDiffusion introduces epipolar guidance for joint camera-pose estimation~\cite{pose_diffusion}. Online localization additionally requires carrying uncertainty from earlier observations into these measurement-conditioned updates.

DnD Filter conditions diffusion on a predicted state and observation features, carrying a single realized state trajectory across updates~\cite{wan_dnd_filter}. DiffPF retains multiple alternatives through propagated particles and equally weighted posterior sampling~\cite{wan_diffpf}, tying the representation of historical uncertainty to the particle budget. Recurrent latent summaries, as developed in Diffusion Forcing for causal generation~\cite{diffusion_forcing}, provide a complementary basis for historical conditioning. AnyAmber++ develops this perspective into a recurrently conditioned diffusion belief for prior-free joint pose and anonymous-association inference under range ambiguity.
\section{Bayesian Diffusion Filtering Formulation}
\label{sec:bayesian_diffusion_formulation}

We formulate online localization as diffusion filtering with recurrent conditioning, combining windowed observations with a recurrent context that summarizes historical evidence.
At online update $t$, let $\mathcal W^t$ denote the pure-history short window available to the estimator, $X^t$ the window-level state to be inferred, $Z^t$ the exteroceptive observations in that window, and $\mathbf u^t$ the odometry or control-like transition input. Their task-specific definitions for AnyAmber++ are given in Sec.~\ref{sec:anyamber_overview}. The principal notation is summarized in Table~\ref{tab:nomenclature}.

\begin{table}[!t]
\caption{Nomenclature}
\label{tab:nomenclature}
\centering
\footnotesize
\renewcommand{\arraystretch}{1.16}
\setlength{\tabcolsep}{3pt}
\begin{tabular}{@{}>{\raggedright\arraybackslash}p{0.26\columnwidth}>{\raggedright\arraybackslash}p{\dimexpr0.74\columnwidth-2\tabcolsep\relax}@{}}
\toprule
\multicolumn{2}{c}{\textbf{Indices and Horizons}} \\
\midrule
$t$, $\tau$ & Online update and physical frame indices \\
$\mathcal W^t$ & Causal observation window \\
$K$, $J$ & Observation and recurrent backpropagation horizons \\
$s$ & Diffusion noise level \\
$k$, $s_k$ & DDIM step index and corresponding noise level \\
\midrule
\multicolumn{2}{c}{\textbf{States and Measurements}} \\
\midrule
$\mathcal F^\tau$ & Task-dependent reference frame \\
$B_i$, $T_{i,m}$ & Robot base frame and mounted tag \\
$\mathcal R^\tau$, $\mathcal I^\tau$ & Active and estimated robot sets \\
${}^{A}\mathbf P_{B_i}$ & Base pose in frame $A$ \\
${}^{A}\mathbf R_{B_i}$, ${}^{A}\mathbf t_{B_i}$ & Base rotation and translation in frame $A$ \\
${}^{A}\mathbf q_{B_i}$ & Base orientation quaternion in frame $A$ \\
${}^{A}\mathbf t_{T_{i,m}}$ & Tag position in frame $A$ \\
${}^{B_i}\mathbf t_{T_{i,m}}$ & Known base-to-tag offset \\
$x^\tau$, $X^t$ & Frame and window localization states \\
$Z^t$, $\mathbf u^t$ & Window observations and odometry inputs \\
$U^t$ & Geometry-consistency energy \\
\midrule
\multicolumn{2}{c}{\textbf{Filtering and Graph Representation}} \\
\midrule
$b^t$ & Filtering belief over the window state \\
$\mathcal C^t$ & Recurrent conditioning context \\
$\mathcal C_k^t$ & Context component at noise level $s_k$ \\
$p_\theta$ & Context-conditioned state model \\
$q_\phi$ & Variational posterior over recurrent context \\
$D_{\theta,\phi}$ & Recurrent typed-graph denoiser \\
$\theta$, $\phi$ & Prediction and context-update parameters \\
$\mathcal G^t$ & Typed temporal graph \\
$\mathcal V^t$, $\mathcal E^t$ & Node and directed-edge sets \\
$\bar{\boldsymbol\Gamma}_k^t$ & Window-level bearing transport plans \\[0.8pt]
\midrule
\multicolumn{2}{c}{\textbf{Diffusion}} \\
\midrule
$N_{\mathrm{fwd}}$, $N_{\mathrm{rev}}$ & Forward steps and reverse DDIM transitions \\
$\beta_s$ & Diffusion noise variance \\
$\alpha_s$, $\bar\alpha_s$ & Per-step and cumulative signal retention \\
$X_s^t$, $X_0^t$ & Noisy and clean vectorized window states \\
$\hat X_{0,s}^t$, $\hat X_{0,k}^t$ & Training and inference clean-state predictions \\[0.8pt]
$\widehat{\boldsymbol\Sigma}_k^t$ & Predicted diagonal state covariances \\[0.8pt]
\bottomrule
\end{tabular}
\end{table}

\textbf{Bayesian filtering:} Given the quantities above, the desired posterior at online update $t$ is the filtering belief after all information up to the current update has been assimilated:
\begin{equation}
b^t(X^t)
\triangleq
p(X^t\mid Z^{1:t},\mathbf u^{1:t}).
\label{eq:filtering_belief}
\end{equation}
Bayesian filtering decomposes this belief into odometry-conditioned prediction and measurement correction:
\begin{equation}
\begin{aligned}
p(X^t\mid Z^{1:t},\mathbf u^{1:t})
&\propto
\underbrace{
p(Z^t\mid X^t)
}_{\text{measurement update}}
\,
\underbrace{
p(X^t\mid Z^{1:t-1},\mathbf u^{1:t})
}_{\text{prediction}}.
\end{aligned}
\label{eq:bayes_filtering_posterior}
\end{equation}

\textbf{Filter learning and challenges:} While \eqref{eq:filtering_belief} defines the desired posterior at a single online update $t$, the shared filtering model is trained by causally unrolling the same update over supervised sequences of $T$ online updates. We denote the resulting ordered sequences by $X^{1:T}\triangleq(X^1,\ldots,X^T)$, $Z^{1:T}\triangleq(Z^1,\ldots,Z^T)$, and $\mathbf u^{1:T}\triangleq(\mathbf u^1,\ldots,\mathbf u^T)$. Each $X^t$ is the window-level state associated with one online update rather than a single-frame state.
For supervised sequences sampled from the data distribution $\mathcal D$, this yields the conditional maximum-likelihood objective of the corresponding window-state sequence:
\begin{equation}
\mathcal J(\theta)
=
\mathbb E_{\mathcal D}
\left[
\log
p_{\theta}
(X^{1:T}\mid Z^{1:T},\mathbf u^{1:T})
\right].
\label{eq:conditional_likelihood_objective}
\end{equation}
Shared model parameters are learned from sequences of $T$ updates using \eqref{eq:conditional_likelihood_objective}. At update $t$, inference uses the available observation and odometry prefix, yielding $p_\theta(X^t\mid Z^{1:t},\mathbf u^{1:t})$ as an approximation to the filtering belief $b^t(X^t)$ in \eqref{eq:filtering_belief}.


\textbf{Recurrent latent structure:} We introduce recurrent conditioning context $\mathcal C^t$ as a compact learned representation of the measurement and odometry history. This representation separates the filtering problem into two coupled questions: how historical information is propagated through $\mathcal C^t$, and how the current context is converted into a distribution over localization states. The context evolves through the first-order transition $p(\mathcal C^t\mid\mathcal C^{t-1},\mathbf u^t)$. The model combines this transition with a context-conditioned state emission $p_\theta(X^t\mid\mathcal C^t)$ and a geometric measurement likelihood $p(Z^t\mid X^t)$. Under these conditional-independence assumptions, the joint distribution factorizes as
\begin{equation}
\begin{aligned}
&p_{\theta}
(X^{1:T},Z^{1:T},\mathcal C^{1:T}\mid\mathbf u^{1:T})\\
&\quad=
\prod_{t=1}^{T}
p_\theta(X^t\mid\mathcal C^t)
p(Z^t\mid X^t)
p(\mathcal C^t\mid\mathcal C^{t-1},\mathbf u^t),
\end{aligned}
\label{eq:latent_filtering_joint}
\end{equation}
where $\mathcal C^0=\mathbf 0$ initializes the recurrent context.

\begin{figure*}[!t]
\centering
\includegraphics[width=\textwidth]{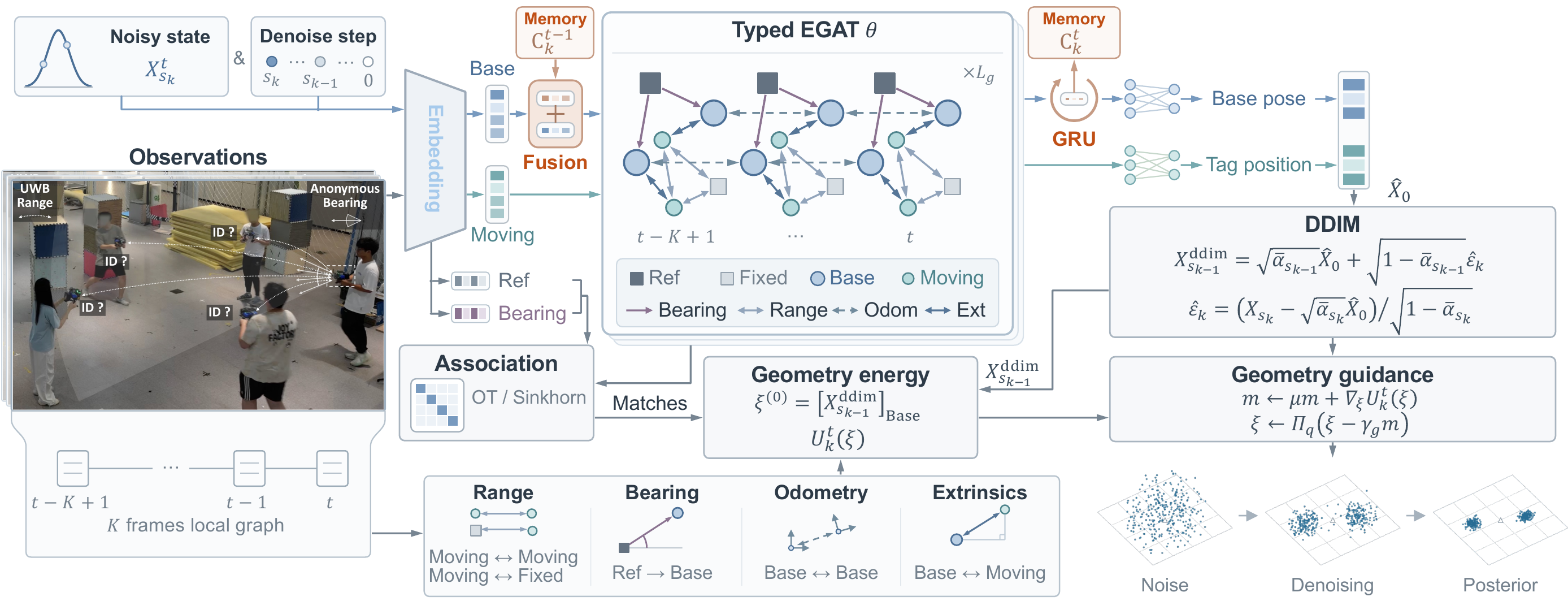}
\caption{AnyAmber++ architecture. The recurrent typed-graph denoiser combines window observations and noisy states with recurrent context to predict clean states and anonymous bearing associations. Clean-state predictions drive DDIM transitions, and geometry guidance refines the samples using measurement constraints. Updated context is retained across online updates at the corresponding diffusion level.}
\label{fig:overview}
\end{figure*}

\textbf{Variational posterior:} Evaluating the conditional likelihood in \eqref{eq:conditional_likelihood_objective} requires generally intractable marginalization over the latent-context trajectory. We approximate the latent-context posterior through a causal variational factorization:
\begin{equation}
q_\phi(\mathcal C^{1:T}\mid Z^{1:T},\mathbf u^{1:T})
=
\prod_{t=1}^{T}
q_\phi(\mathcal C^t
\mid
\mathcal C^{t-1},\mathbf u^t,Z^t).
\label{eq:causal_context_posterior}
\end{equation}
The causal factorization propagates historical information through $\mathcal C^{t-1}$, with $\mathbf u^t$ and $Z^t$ supplying predictive and corrective information, respectively.

For compactness, define $Q_\phi=q_\phi(\mathcal C^{1:T}\mid Z^{1:T},\mathbf u^{1:T})$ and $P_\theta=p_\theta(X^{1:T},\mathcal C^{1:T}\mid Z^{1:T},\mathbf u^{1:T})$.
Rewriting the latent-context integral as an expectation under $Q_\phi$ and applying Jensen's inequality gives a lower bound on the conditional log-likelihood:
\begin{equation}
\begin{aligned}
&\log p_\theta(X^{1:T}\mid Z^{1:T},\mathbf u^{1:T})\\
&=\log\int P_\theta\,d\mathcal C^{1:T}
=\log\mathbb E_{Q_\phi}\!\left[\frac{P_\theta}{Q_\phi}\right]\\
&\geq\mathbb E_{Q_\phi}\!\left[\log\frac{P_\theta}{Q_\phi}\right]\\
&=\mathbb E_{Q_\phi}[\log P_\theta]
-\mathbb E_{Q_\phi}[\log Q_\phi].
\end{aligned}
\label{eq:jensen_context_bound}
\end{equation}
The $P_{\theta}$ term can be expanded using the conditional probability identity and the latent filtering model in \eqref{eq:latent_filtering_joint}:
\begin{equation}
\begin{aligned}
&p_{\theta}
(X^{1:T},\mathcal C^{1:T}
\mid Z^{1:T},\mathbf u^{1:T})\\
&=
\frac{
p_{\theta}
(X^{1:T},Z^{1:T},\mathcal C^{1:T}
\mid \mathbf u^{1:T})
}{
p(Z^{1:T}\mid\mathbf u^{1:T})
}\\
&\propto
\prod_{t=1}^{T}
p_\theta(X^t\mid\mathcal C^t)
p(Z^t\mid X^t)
p(\mathcal C^t\mid\mathcal C^{t-1},\mathbf u^t).
\end{aligned}
\label{eq:conditional_joint_expansion}
\end{equation}
Substituting \eqref{eq:conditional_joint_expansion} and \eqref{eq:causal_context_posterior} into \eqref{eq:jensen_context_bound} yields the expanded variational bound $\mathcal L(\theta,\phi)$:
\begin{equation}
\begin{aligned}
\mathcal L(\theta,\phi)
=
\mathbb E_{q_\phi}
\bigg[
&\sum_{t=1}^{T}
\log p_\theta(X^t\mid\mathcal C^t)
+
\sum_{t=1}^{T}
\log p(Z^t\mid X^t)\\
&+
\sum_{t=1}^{T}
\log p(\mathcal C^t\mid\mathcal C^{t-1},\mathbf u^t)\\
&-
\sum_{t=1}^{T}
\log q_\phi(\mathcal C^t\mid\mathcal C^{t-1},\mathbf u^t,Z^t)
\bigg]
+\mathrm{const}.
\end{aligned}
\label{eq:expanded_variational_bound}
\end{equation}
The observation term $\log p(Z^t\mid X^t)$, which is determined by the fixed measurement model, contains no trainable dependence on $\theta$ or $\phi$ for a given trajectory and can therefore be absorbed into the constant term. Defining $q_\phi^t=q_\phi(\mathcal C^t\mid\mathcal C^{t-1},\mathbf u^t,Z^t)$ and $p^t=p(\mathcal C^t\mid\mathcal C^{t-1},\mathbf u^t)$, the optimization-relevant part of the bound becomes
\begin{equation}
\begin{aligned}
\mathcal L(\theta,\phi)
=&
\sum_{t=1}^{T}
\mathbb E_{q_\phi}
\left[
\log p_\theta(X^t\mid \mathcal C^t)
\right]\\
&-
\sum_{t=1}^{T}
\mathbb E_{q_\phi(\mathcal C^{t-1})}
\left[
D_{\mathrm{KL}}
\left(
q_\phi^t\,\|\,p^t
\right)
\right].
\end{aligned}
\label{eq:variational_filtering_bound}
\end{equation}
Maximizing this variational bound jointly optimizes the context-conditioned state model $p_\theta(X^t\mid\mathcal C^t)$ and the latent filtering context inference network $q_\phi^t$.
The $\log p_\theta$ term encourages the inferred context $\mathcal C^t$ to support a high-likelihood distribution over the true state. The $D_{\mathrm{KL}}$ term measures how far the measurement-conditioned context posterior $q_\phi^t$ departs from the odometry-conditioned predictive prior $p^t$, mirroring the prediction-correction balance in Bayesian filtering.

\textbf{Filtering approximation:}
Using the recurrent context as a learned summary of the available observation and odometry history, we approximate the filtering belief by the following context-conditioned mixture:
\begin{equation}
\begin{aligned}
b^t(X^t)
&\approx
\int
p_\theta(X^t\mid\mathcal C^t)\,
q_\phi(\mathcal C^t\mid Z^{1:t},\mathbf u^{1:t})
\,d\mathcal C^t,
\end{aligned}
\label{eq:composite_filtering_distribution}
\end{equation}
where $q_\phi(\mathcal C^t\mid Z^{1:t},\mathbf u^{1:t})$ is the current-context marginal induced by the causal recursion in \eqref{eq:causal_context_posterior}. The decomposition in \eqref{eq:composite_filtering_distribution} separates conditional state generation through $p_\theta$ from causal context inference through $q_\phi$.

\textbf{Implementation of $p_\theta$:}
To preserve an implicit, potentially multimodal representation, we identify the abstract localization state $X^t$ with the clean diffusion state $X^t_0$ and instantiate the conditional state model with reverse diffusion:
\begin{equation}
p_\theta(X^t\mid \mathcal C^t)
\triangleq
p_\theta^{\mathrm{diff}}(X^t_0\mid \mathcal C^t),
\label{eq:context_conditioned_diffusion_belief}
\end{equation}
where $p_\theta^{\mathrm{diff}}$ denotes the clean-state distribution induced by conditional reverse denoising from Gaussian noise. The denoiser and DDIM sampling procedure are detailed in Sec.~\ref{sec:recurrent_diffusion_graph_model}.

\textbf{Implementation of $q_\phi$:}
$\mathcal C^t$ serves as a compact statistic for propagating information relevant to the current state belief, rather than as an independently generated output.
Maintaining a full stochastic distribution over $\mathcal C^t$ would require both online latent sampling and tractable distributional forms for evaluating its divergence from the predictive prior, thereby introducing additional stochasticity and computation, which is unnecessary in practice.
We consequently approximate the concentrated variational posterior by its mean and parameterize this mean with a deterministic recurrent function, implemented as an RNN- or GRU-style update:
\begin{equation}
\begin{aligned}
\mathcal C^t
&\approx
\mathbb E_{q_\phi}
\left[
\mathcal C^t
\mid
\mathcal C^{t-1},\mathbf u^t,Z^t
\right]\\
&\triangleq
R_\phi(\mathcal C^{t-1},\mathbf u^t,Z^t).
\end{aligned}
\label{eq:deterministic_context_update}
\end{equation}

\textbf{KLD as a regularizer:} Under this deterministic approximation, the KL term in \eqref{eq:variational_filtering_bound} is not evaluated as an explicit distributional loss. Instead, it motivates controlling the departure of the measurement-updated context from its predictive counterpart.
This regularizing role can be imposed through an explicit first-order random-walk prior, a learned predictive prior, or implicitly through a gated recurrent update.
We adopt the implicit realization: the GRU update gate balances retention of the odometry-propagated context against correction by the current graph evidence, and recurrent rollout training learns this balance end-to-end from the downstream localization objectives.
We omit an additional prior-matching objective in the default configuration, as neither tested variant improves zero-shot localization (Sec.~\ref{sec:context_prior_variants}).

\textbf{Discussion:} AnyAmber++ combines causal context inference through $q_\phi$ with conditional state generation through $p_\theta$. Recurrent context retains historical evidence across updates to condition a potentially multimodal localization belief. Sec.~\ref{sec:anyamber_overview} defines the task-specific states, measurements, and transition inputs.
\section{AnyAmber++: Problem Statement}
\label{sec:anyamber_overview}

Joint pre-training across localization tasks requires a common representation of different reference frames, state spaces, robot and tag counts, sensing modalities, and measurement topologies. AnyAmber++ maps these tasks to a shared window-level state and typed geometric representation for cross-dataset pre-training and scene-specific adaptation. This section defines the task interface for the recurrent filtering formulation in Sec.~\ref{sec:bayesian_diffusion_formulation}.

\subsection{Unified Reference-frame Localization}
\label{sec:unified_reference_frame}
We jointly estimate robot base poses and position-only tag variables. Let $B_i$ denote the base frame of robot $i$ and $T_{i,m}$ its $m$-th mounted tag.
To unify map-frame absolute localization and reference-robot-frame relative localization, we express all variables in a task-dependent reference coordinate frame $\mathcal{F}^{\tau}$:

\begin{equation}
\mathcal{F}^{\tau}=
\begin{cases}
\mathcal{F}^{W}, & \text{single-robot global localization},\\
\mathcal{F}_{B_r}^{\tau}, & \text{multi-robot relative localization}
\end{cases}.
\label{eq:reference_frame}
\end{equation}
Specifically, $\mathcal{F}^{\tau}$ represents the stationary world or map frame for single-robot global localization. For multi-robot relative localization, it is instantiated as the base frame of the reference robot $r$ at time step $\tau$, which may evolve over time.

For a generic coordinate frame $A$, the base pose is ${}^{A}\mathbf P_{B_i}^{\tau}=\left[\begin{smallmatrix}{}^{A}\mathbf R_{B_i}^{\tau}&{}^{A}\mathbf t_{B_i}^{\tau}\\\mathbf 0^\top&1\end{smallmatrix}\right]\in\SE(3)$, with rotation ${}^{A}\mathbf R_{B_i}^{\tau}\in\SO(3)$ and translation ${}^{A}\mathbf t_{B_i}^{\tau}\in\mathbb R^3$. At time step $\tau$, the state $x^\tau$ comprises the base pose ${}^{\mathcal{F}^{\tau}}\mathbf{P}_{B_i}^{\tau}$ of every robot under estimation and its tag positions ${}^{\mathcal{F}^{\tau}}\mathbf{t}_{T_{i,m}}^{\tau}\in\mathbb{R}^3$.
Without prior constraints, localization from UWB ranges and anonymous bearing observations at a single time step may admit multiple geometrically feasible solutions, while odometry constraints cannot be leveraged due to the lack of temporal coupling. To improve local temporal observability, we formulate the problem over a short temporal window $\mathcal{W}^{t}$ and jointly estimate the state variables $X^t$ within this window.

\begin{equation}
\begin{aligned}
x^\tau
&=
\left\{{}^{\mathcal{F}^{\tau}}\mathbf{P}_{B_i}^{\tau}\right\}_{i\in\mathcal{I}^{\tau}}
\cup
\left\{{}^{\mathcal{F}^{\tau}}\mathbf{t}_{T_{i,m}}^{\tau}\right\}_{i\in\mathcal{I}^{\tau},m\in\mathcal{M}_i},\\
\mathcal{W}^{t}
&=\{t-K+1,\ldots,t\},\\
X^t
&=\{x^\tau\}_{\tau\in\mathcal{W}^{t}},
\end{aligned}
\label{eq:state_window_definitions}
\end{equation}
where $\mathcal{I}^{\tau}$ contains the estimated robot indices and $\mathcal{M}_i$ indexes the tags mounted on robot $i$. For multi-robot localization, $\mathcal I^\tau=\mathcal R^\tau\setminus\{r\}$, where $\mathcal R^\tau$ is the active robot set and $r$ is the reference robot. For single-robot localization, $\mathcal I^\tau$ contains the localized robot. The scalar $K$ is the number of consecutive frames indexed by $\mathcal W^t$, and $X^t$ collects their states. Since this window contains only past and current measurements, bidirectional message passing inside it strengthens local temporal constraints without violating online causality.

\subsection{Measurement Factors and Geometry Energy}
\label{sec:geometry_energy}
For the current short-horizon window $\mathcal W^t$, we separate exteroceptive geometric measurements from odometry input:
\begin{equation}
Z^t=\left\{
Z^t_{\mathrm{rng}},Z^t_{\mathrm{bear}},Z^t_{\mathrm{ext}}
\right\},
\qquad
\mathbf u^t=Z^t_{\mathrm{odom}},
\label{eq:window_observations}
\end{equation}
where $Z^t_{\mathrm{rng}}$, $Z^t_{\mathrm{bear}}$, and $Z^t_{\mathrm{ext}}$ denote range observations, anonymous bearing observations, and known base-to-tag extrinsic observations inside $\mathcal{W}^{t}$, while $\mathbf u^t$ denotes the odometry or control-like transition input. Given a candidate window state $X^t$, we collect the implemented measurement and transition consistency terms in the geometry energy
\begin{equation}
\begin{aligned}
U^t(X;Z^t,\mathbf u^t)
&=
\lambda_r\mathcal{E}_{\mathrm{rng}}
+\lambda_b\mathcal{E}_{\mathrm{bear}}
+\lambda_o\mathcal{E}_{\mathrm{odom}}
+\lambda_e\mathcal{E}_{\mathrm{ext}}.
\end{aligned}
\label{eq:geometry_energy}
\end{equation}
Smaller values indicate stronger current-window consistency. The coefficients $\lambda_r$, $\lambda_b$, $\lambda_o$, and $\lambda_e$ balance the residual scales. The geometric factor set $\mathcal A^t$ contains the subsets $\mathcal A^t_{\mathrm{rng}}$, $\mathcal A^t_{\mathrm{bear}}$, $\mathcal A^t_{\mathrm{ext}}$, and $\mathcal A^t_{\mathrm{odom}}$. Within $\mathcal W^t$, range, bearing, and extrinsic factors constrain states within each physical frame, and odometry factors couple adjacent frames.

\textbf{Range:} To construct a unified ranging model, we reinterpret each known map anchor $K_\ell$ in single-robot localization as a virtual tag attached to a virtual reference robot, with its position treated as a known tag extrinsic.
This abstraction allows a common tag-to-tag range residual in the reference frame $\mathcal F^\tau$ to cover both anchor-tag and inter-robot ranging:
\begin{equation}
\begin{aligned}
r^{\mathrm{rng},\tau}_{i,m,j,n}
&=
\left\|
{}^{\mathcal{F}^{\tau}}\mathbf{t}_{T_{i,m}}^{\tau}
-
{}^{\mathcal{F}^{\tau}}\mathbf{t}_{T_{j,n}}^{\tau}
\right\|_2
-d^{i,m,\tau}_{j,n},\\
\mathcal{E}_{\mathrm{rng}}
&=
\sum_{(\tau,i,m,j,n)\in\mathcal{A}^{t}_{\mathrm{rng}}}
\left(r^{\mathrm{rng},\tau}_{i,m,j,n}\right)^2,
\end{aligned}
\label{eq:range_energy}
\end{equation}
where $d^{i,m,\tau}_{j,n}$ is the measured UWB range between tags $T_{i,m}$ and $T_{j,n}$ at frame $\tau$.

\textbf{Extrinsic:} Known base-to-tag offsets provide a rigid-body consistency factor between the estimated base pose and each mounted tag, transferring tag-level range information to the base pose:
\begin{equation}
\begin{aligned}
\mathbf{r}^{\mathrm{ext},\tau}_{i,m}
&=
{}^{\mathcal{F}^{\tau}}\mathbf{t}_{T_{i,m}}^{\tau}
-
\left(
{}^{\mathcal{F}^{\tau}}\mathbf{R}_{B_i}^{\tau}
{}^{B_i}\mathbf{t}_{T_{i,m}}
+
{}^{\mathcal{F}^{\tau}}\mathbf{t}_{B_i}^{\tau}
\right),\\
\mathcal{E}_{\mathrm{ext}}
&=
\sum_{(\tau,i,m)\in\mathcal{A}^{t}_{\mathrm{ext}}}
\left\|\mathbf{r}^{\mathrm{ext},\tau}_{i,m}\right\|_2^2,
\end{aligned}
\label{eq:ext_energy}
\end{equation}
where ${}^{B_i}\mathbf{t}_{T_{i,m}}$ is the known mounting offset of tag $T_{i,m}$ in robot $i$'s body frame.

\textbf{Bearing:} In the multi-robot setting, visual or angle-based detections at physical frame $\tau$ provide anonymous unit bearing observations ${}^{\mathcal{F}^{\tau}}\mathbf{b}^{\tau}_{q}$, $q=1,\ldots,Q^\tau$, where $q$ indexes a candidate detection slot. Each bearing points from the reference frame $\mathcal F^\tau\equiv\mathcal F_{B_r}^\tau$ toward a detected target. For each estimated robot $i\in\mathcal I^\tau$, the predicted bearing is
\begin{equation}
\begin{aligned}
{}^{\mathcal{F}^{\tau}}\tilde{\mathbf{b}}_{i}^{\tau}
&=
\frac{
{}^{\mathcal{F}^{\tau}}\mathbf{t}_{B_i}^{\tau}
}{
\left\|
{}^{\mathcal{F}^{\tau}}\mathbf{t}_{B_i}^{\tau}
\right\|_2
},
\quad
i\in\mathcal I^\tau.
\end{aligned}
\end{equation}
For candidate associations between predicted bearings and anonymous observations, the bearing residuals and their weighted energy are defined as follows:
\begin{equation}
\begin{aligned}
\mathcal{A}^{t}_{\mathrm{bear}}
&\subseteq
\bigcup_{\tau\in\mathcal W^t}
\bigl(\{\tau\}\times\mathcal I^\tau\times\{1,\ldots,Q^\tau\}\bigr),\\
\mathbf{r}^{\mathrm{bear},\tau}_{i,q}
&=
{}^{\mathcal{F}^{\tau}}\tilde{\mathbf{b}}_{i}^{\tau}
-
{}^{\mathcal{F}^{\tau}}\mathbf{b}_{q}^{\tau},\\
\mathcal{E}_{\mathrm{bear}}
&=
\sum_{(\tau,i,q)\in\mathcal{A}^{t}_{\mathrm{bear}}}
\omega_{i,q}^{\tau}
\left\|\mathbf{r}^{\mathrm{bear},\tau}_{i,q}\right\|_2^2,
\end{aligned}
\label{eq:bearing_energy}
\end{equation}
where $\mathcal A^t_{\mathrm{bear}}$ contains the time-indexed candidate associations and $\omega_{i,q}^{\tau}$ is the association weight supplied by the graph-conditioned optimal-transport module in Sec.~\ref{sec:bearing_association} during inference-time guidance. The soft transport plan is trained separately through the association loss in Sec.~\ref{sec:training_losses}.

\textbf{Odometry:} Odometry introduces temporal factors that couple adjacent poses in the short-horizon window $\mathcal{W}^{t}$.
Let $\mathbf{O}_{B_i}^{\tau-1,\tau}\in\SE(3)$ denote the odometric increment of robot $i$, mapping coordinates from its body frame at $\tau$ into its body frame at $\tau-1$. The reference increment $\mathbf{O}_{B_r}^{\tau-1,\tau}$ follows the same convention.
Odometry propagates the previous pose ${}^{\mathcal{F}^{\tau-1}}\mathbf{P}_{B_i}^{\tau-1}$ to the current prediction ${}^{\mathcal{F}^{\tau}}\tilde{\mathbf{P}}_{B_i}^{\tau}$, accounting for motion of both the reference and estimated robots:
\begin{equation}
{}^{\mathcal{F}^{\tau}}\tilde{\mathbf{P}}_{B_i}^{\tau}
=
\left(\mathbf{O}_{B_r}^{\tau-1,\tau}\right)^{-1}
{}^{\mathcal{F}^{\tau-1}}\mathbf{P}_{B_i}^{\tau-1}
\mathbf{O}_{B_i}^{\tau-1,\tau}.
\end{equation}

For single-robot localization in a fixed map coordinate frame, $\mathbf{O}_{B_r}^{\tau-1,\tau}=\mathbf{I}$, so the prediction degenerates to the standard odometry propagation model.
The set $\mathcal A^t_{\mathrm{odom}}$ contains active pairs $(i,\tau)$ whose adjacent frames $\tau-1$ and $\tau$ both lie in $\mathcal W^t$. The odometry residual and energy are
\begin{equation}
\begin{aligned}
\mathbf{r}^{\mathrm{odom}}_{i,\tau}
&=
\Log
\left(
\left({}^{\mathcal{F}^{\tau}}\tilde{\mathbf{P}}_{B_i}^{\tau}\right)^{-1}
{}^{\mathcal{F}^{\tau}}\mathbf{P}_{B_i}^{\tau}
\right),\\
\mathcal{E}_{\mathrm{odom}}
&=
\sum_{(i,\tau)\in\mathcal{A}^{t}_{\mathrm{odom}}}
\left\|\mathbf{r}^{\mathrm{odom}}_{i,\tau}\right\|_2^2,
\end{aligned}
\label{eq:odom_residual}
\end{equation}
where $\Log:\SE(3)\to\mathbb R^6$ returns the vector coordinates of the Lie logarithm of the pose discrepancy.
%
\section{AnyAmber++: Architecture}
\label{sec:recurrent_diffusion_graph_model}
Fig.~\ref{fig:overview} presents the AnyAmber++ architecture, which integrates a recurrent typed-graph denoiser with DDIM sampling and geometric guidance. The denoiser combines current graph evidence with recurrent context to predict the clean state and infer anonymous bearing associations.

\begin{table*}[!t]
\caption{Task-dependent node roles and model treatment}
\label{tab:typed_nodes}
\centering
\footnotesize
\setlength{\tabcolsep}{2.5pt}
\renewcommand{\arraystretch}{1.18}
\begin{tabular}{@{}l
>{\raggedright\arraybackslash}p{0.22\textwidth}
>{\raggedright\arraybackslash}p{0.28\textwidth}
>{\centering\arraybackslash}p{0.15\textwidth}
>{\centering\arraybackslash}p{0.15\textwidth}@{}}
\toprule
\multicolumn{1}{c}{\multirow{2}{*}{\textbf{Node Type}}}
& \multicolumn{2}{c}{\textbf{Task-dependent Semantics}}
& \multicolumn{2}{c}{\textbf{Model Treatment}} \\
\cmidrule(lr){2-3}\cmidrule(l){4-5}
& \multicolumn{1}{>{\centering\arraybackslash}p{0.22\textwidth}}{\textbf{Single-robot Localization}}
& \multicolumn{1}{>{\centering\arraybackslash}p{0.28\textwidth}}{\textbf{Multi-robot Localization}}
& \multicolumn{1}{>{\centering\arraybackslash}p{0.15\textwidth}}{\textbf{Diffusion Treatment}}
& \multicolumn{1}{>{\centering\arraybackslash}p{0.15\textwidth}}{\textbf{Persistent Context}} \\
\midrule
\NodeRef
& World/map frame $\mathcal F^W$.
& Base frame $\mathcal F_{B_r}^{\tau}$ of reference robot $r$.
& Conditioning only
& -- \\
\NodeFixed
& Known map anchor $K_\ell$.
& Known tag mounted on reference robot $r$.
& Conditioning only
& -- \\
\midrule
\NodeBase
& Pose of the localized robot base expressed in $\mathcal F^W$.
& Poses of non-reference robot bases expressed in $\mathcal F_{B_r}^{\tau}$.
& Denoised 6-DoF pose
& $\mathcal C^t_{v,k}$ \\
\NodeMoving
& Position of a tag mounted on the localized robot, expressed in $\mathcal F^W$.
& Positions of tags mounted on non-reference robots, expressed in $\mathcal F_{B_r}^{\tau}$.
& Denoised 3-D position
& -- \\
\bottomrule
\end{tabular}
\end{table*}

\subsection{Context-conditioned Diffusion Belief}
\label{sec:context_diffusion_belief}
The diffusion model in \eqref{eq:context_conditioned_diffusion_belief} uses Gaussian corruption during training and DDIM sampling with recurrent context during online inference.

For diffusion, each base pose is vectorized as
\begin{equation}
\operatorname{vec}_{\mathrm{pose}}
\left(
{}^{\mathcal F^\tau}\mathbf P_{B_i}^{\tau}
\right)
\!=\!
\begin{bmatrix}
\bigl({}^{\mathcal F^\tau}\mathbf t_{B_i}^{\tau}\bigr)^\top &
\bigl({}^{\mathcal F^\tau}\mathbf q_{B_i}^{\tau}\bigr)^\top
\end{bmatrix}^{\top}
\in\mathbb R^7,
\label{eq:pose_vector}
\end{equation}
where ${}^{\mathcal F^\tau}\mathbf q_{B_i}^{\tau}$ is the quaternion representation of ${}^{\mathcal F^\tau}\mathbf R_{B_i}^{\tau}$. The state $X^t_0$ stacks these pose vectors and the 3-D tag positions over $\mathcal W^t$, on which Gaussian corruption is applied directly. Corruption is applied to the quaternion components in Euclidean space. Quaternion estimates are normalized before conversion to rotation matrices in $\mathrm{SO}(3)$.

Let $s=0$ denote the clean state and $s=1,\ldots,N_{\mathrm{fwd}}$ the forward diffusion levels. For noise variances $\beta_s\in(0,1)$, define $\alpha_s=1-\beta_s$, $\bar\alpha_s=\prod_{u=1}^{s}\alpha_u$, and $\bar\alpha_0=1$. Training samples noisy states through
\begin{equation}
X_s^t=\sqrt{\bar\alpha_s}X_0^t
+\sqrt{1-\bar\alpha_s}\boldsymbol\epsilon,
\qquad
\boldsymbol\epsilon\sim\mathcal N(\mathbf 0,\mathbf I).
\label{eq:noisy_state}
\end{equation}
During training, a single recurrent context is propagated across successive windows, each evaluated at an independently sampled diffusion level (Sec.~\ref{sec:rollout_training}).

\begin{figure}[!t]
\centering
\includegraphics[width=\columnwidth]{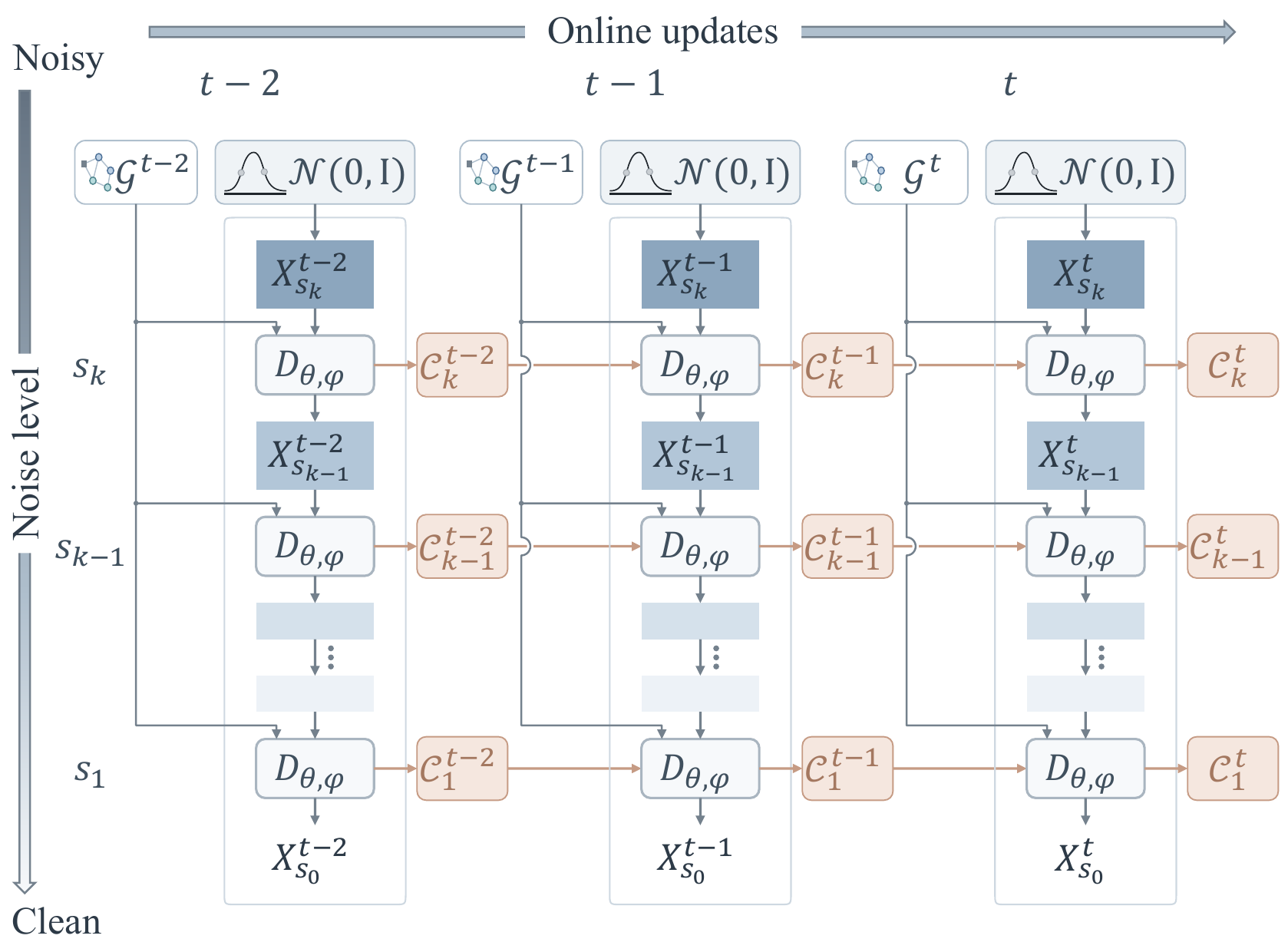}
\caption{Online DDIM inference with noise-level-indexed recurrent context. Each update starts from independent Gaussian noise, with graph evidence $\mathcal G^t$ conditioning all denoising levels. Context $\mathcal C_k^t$ propagates across online updates only at the corresponding noise level $s_k$.}
\label{fig:noise_level_context_propagation}
\end{figure}

Online inference traverses the selected noise levels $N_{\mathrm{fwd}}=s_{N_{\mathrm{rev}}}>\cdots>s_0=0$ through $N_{\mathrm{rev}}$ DDIM transitions. Each DDIM step maintains a separate recurrent context across online updates,
\begin{equation}
\mathcal C^t
\triangleq
\left\{
\mathcal C_k^t
\right\}_{k=1}^{N_{\mathrm{rev}}},
\qquad
\mathcal C_k^0=\mathbf 0.
\label{eq:step_indexed_context_bank}
\end{equation}
At noise level $s_k$, the recurrent typed-graph denoiser predicts the clean state $\hat X^t_{0,k}$ and its diagonal uncertainty $\widehat{\boldsymbol\Sigma}^t_k$, estimates the bearing transport plan $\bar{\boldsymbol\Gamma}^t_k$, and updates the corresponding context $\mathcal C_k^t$:
\begin{equation}
\left(
\hat X^t_{0,k},
\widehat{\boldsymbol\Sigma}^t_k,
\bar{\boldsymbol\Gamma}^t_k,
\mathcal C_k^t
\right)
=
D_{\theta,\phi}
\left(
X^t_{s_k},s_k;
\mathcal{G}^{t},\mathcal C_k^{t-1}
\right),
\label{eq:graph_denoiser}
\end{equation}
where $\mathcal{G}^{t}$ is the typed temporal graph containing the current short-horizon measurements and odometry constraints. The parameters $\theta$ govern graph representation, state and uncertainty prediction, and bearing association, whereas $\phi$ governs the recurrent context update.
Fig.~\ref{fig:noise_level_context_propagation} illustrates denoising within each update and context propagation across updates.

With the predicted clean state, the implied noise is
\begin{equation}
\widehat{\boldsymbol\epsilon}^t_k
=
\frac{
X^t_{s_k}-\sqrt{\bar\alpha_{s_k}}\hat X^t_{0,k}
}{
\sqrt{1-\bar\alpha_{s_k}}
}.
\label{eq:ddim_implied_noise}
\end{equation}
The DDIM update \cite{ddim} is
\begin{equation}
\begin{aligned}
\sigma_k
&=
\eta
\sqrt{
\frac{1-\bar\alpha_{s_{k-1}}}{1-\bar\alpha_{s_k}}
\left(
1-\frac{\bar\alpha_{s_k}}{\bar\alpha_{s_{k-1}}}
\right)
},\\
X^{t,\mathrm{ddim}}_{s_{k-1}}
&=
\sqrt{\bar\alpha_{s_{k-1}}}\hat X^t_{0,k}
+
\sqrt{1-\bar\alpha_{s_{k-1}}-\sigma_k^2}
\widehat{\boldsymbol\epsilon}^t_k
+
\sigma_k\boldsymbol\epsilon_k,
\end{aligned}
\label{eq:ddim_reverse_step}
\end{equation}
where $\boldsymbol\epsilon_k\sim\mathcal N(\mathbf 0,\mathbf I)$ and $\eta$ controls DDIM stochasticity. Since $s_0=0$ and $\bar\alpha_0=1$, the final transition at $k=1$ reduces to the clean prediction $X^{t,\mathrm{ddim}}_{s_0}=\hat X^t_{0,1}$.

\subsection{Recurrent Typed-Graph Denoiser}
\label{sec:graph_denoiser}
To accommodate varying robot counts, tag availability, anchor configurations, and measurement connectivity, AnyAmber++ uses a typed temporal graph. Edge-aware message passing integrates sampled variables and known geometric inputs, while recurrent context carries historical evidence beyond the observation window.

\textbf{Typed graph construction:} Node types encode the roles of geometric entities, while edge types specify their relations. The window graph is defined as
\begin{subequations}
\begin{align}
\mathcal{G}^{t}
&=
(\mathcal{V}^{t},\mathcal{E}^{t},\phi_v,\phi_e),
\label{eq:graph}\\
\mathcal{V}^{t}
&=
\mathcal{V}^{t}_{\NodeRef}
\cup
\mathcal{V}^{t}_{\NodeBase}
\cup
\mathcal{V}^{t}_{\NodeMoving}
\cup
\mathcal{V}^{t}_{\NodeFixed},
\label{eq:node_set}\\
\mathcal{E}^{t}
&=
\mathcal{E}^{t}_{\mathrm{rng}}
\cup
\mathcal{E}^{t}_{\mathrm{bear}}
\cup
\mathcal{E}^{t}_{\mathrm{ext}}
\cup
\mathcal{E}^{t}_{\mathrm{odom}},
\label{eq:edge_set}
\end{align}
\end{subequations}
where $\phi_v$ and $\phi_e$ denote the node- and edge-type maps. Under the reference-frame convention in Sec.~\ref{sec:unified_reference_frame}, \NodeBase{} and \NodeMoving{} nodes form the diffused state, \NodeRef{} and \NodeFixed{} nodes provide known geometric inputs, and only \NodeBase{} nodes retain recurrent context across updates (Table~\ref{tab:typed_nodes}).

The graph edges in $\mathcal E^t$ encode the geometric relations associated with the factor sets $\mathcal A^t_{\mathrm{rng}}$, $\mathcal A^t_{\mathrm{bear}}$, $\mathcal A^t_{\mathrm{ext}}$, and $\mathcal A^t_{\mathrm{odom}}$ in Sec.~\ref{sec:geometry_energy}, with connectivity and features summarized in Table~\ref{tab:typed_edges}. Range, extrinsic, and odometry relations use reciprocal directed edges, whereas anonymous bearing observations define directed candidate edges from \NodeRef{} to \NodeBase{} nodes. Odometry edges $\mathcal E^t_{\mathrm{odom}}$ connect every pair of frames in $\mathcal W^t$ through accumulated increments, extending the adjacent-frame factors $\mathcal A^t_{\mathrm{odom}}$ for message passing.

\begin{table*}[!t]
\caption{Task-dependent edge relations and encodings}
\label{tab:typed_edges}
\centering
\footnotesize
\setlength{\tabcolsep}{3pt}
\renewcommand{\arraystretch}{1.18}
\begin{tabular}{@{}l
>{\centering\arraybackslash}p{0.20\textwidth}
>{\centering\arraybackslash}p{0.27\textwidth}
>{\raggedright\arraybackslash}p{0.30\textwidth}
c@{}}
\toprule
\multicolumn{1}{c}{\multirow{2}{*}{\textbf{Edge Type}}}
& \multicolumn{2}{c}{\textbf{Task-dependent Relations}}
& \multicolumn{2}{c}{\textbf{Edge Encoding}} \\
\cmidrule(lr){2-3}\cmidrule(l){4-5}
& \multicolumn{1}{>{\centering\arraybackslash}p{0.20\textwidth}}{\textbf{Single-robot Localization}}
& \multicolumn{1}{>{\centering\arraybackslash}p{0.27\textwidth}}{\textbf{Multi-robot Localization}}
& \multicolumn{1}{>{\centering\arraybackslash}p{0.30\textwidth}}{\textbf{Feature}}
& \multicolumn{1}{c}{\textbf{Dim.}} \\
\midrule
Range
& $\NodeMoving\leftrightarrow\NodeFixed$
& $\NodeMoving\leftrightarrow\NodeFixed$ or $\NodeMoving\leftrightarrow\NodeMoving$
& Measured range $d^{i,m,\tau}_{j,n}$
& 1 \\
Bearing
& --
& $\NodeRef\rightarrow\NodeBase$
& Anonymous bearing ${}^{\mathcal F^{\tau}}\mathbf b_q^{\tau}$
& 3 \\
Extrinsic
& $\NodeBase\leftrightarrow\NodeMoving$
& $\NodeBase\leftrightarrow\NodeMoving$
& Known tag offset ${}^{B_i}\mathbf t_{T_{i,m}}$
& 3 \\
Odometry
& $\NodeBase^{\tau}\leftrightarrow\NodeBase^{\tau'}$
& $\NodeBase^{\tau}\leftrightarrow\NodeBase^{\tau'}$
& Concatenated reference and target odometry increments
& 14 \\
\bottomrule
\end{tabular}
\end{table*}

\textbf{Node encoding:} At noise level $s_k$, let $\mathbf f^t_{v,k}$ denote the pose or position input of node $v$. Sampled nodes (\NodeBase{} and \NodeMoving{}) use the current noisy poses or positions in $X^t_{s_k}$, and known nodes (\NodeRef{} and \NodeFixed{}) use the fixed geometric inputs in $\mathcal G^t$. Type-specific linear maps combine these inputs with diffusion-level embeddings in a common feature space as
\begin{equation}
\bar{\mathbf z}^t_{v,k}
=
\mathbf W^{\mathrm{merge}}_{\phi_v(v)}
\left[
\mathbf W^{\mathrm{node}}_{\phi_v(v)}\mathbf f^t_{v,k}
\,\Vert\,
\boldsymbol\psi^{\mathrm{diff}}_{v,k}
\right],
\qquad
v\in\mathcal V^t,
\label{eq:node_encoding}
\end{equation}
where $\Vert$ denotes concatenation. The embedding $\boldsymbol\psi^{\mathrm{diff}}_{v,k}$ is produced by a shared diffusion-level encoder, using the current diffusion index for sampled nodes and a fixed zero input for known nodes.

\textbf{Context fusion:} To guide current pose inference with evidence accumulated beyond the observation window, we fuse recurrent context with the encoded \NodeBase{} features. Odometry conditions the historical context on inter-update motion before fusion. Let $L_c$ denote the number of stacked GRU layers. Each \NodeBase{} node index $v$ identifies a robot and its relative slot within the observation window. Under a stable topology, the same slot is reused across online updates as its associated physical frame advances by one. At noise level $s_k$, the denoiser retrieves the corresponding bank component,
\begin{equation}
\mathcal C_k^{t-1}
=
\left\{
\mathbf c^{\ell,t-1}_{v,k}
\mid
v\in\mathcal V^{t-1}_{\NodeBase},\ \ell=1,\ldots,L_c
\right\},
\label{eq:memory_bank}
\end{equation}
where $\mathbf c^{\ell,t-1}_{v,k}$ is the $\ell$-th context token carried from the same window slot and DDIM noise level of the previous update. For a node occupying physical frame $\tau$ in the current window, written $v=B_i^\tau$, the denoiser projects the reference and target odometry increments into a transition feature,
\begin{equation}
\begin{aligned}
\mathbf o^t_v
&=
\mathbf W^{\mathrm{odom}}\operatorname{vec}_{\mathrm{pose}}
\!\left(\mathbf O_{B_r}^{\tau-1,\tau}\right)
\\
&\quad\Vert\,
\mathbf W^{\mathrm{odom}}\operatorname{vec}_{\mathrm{pose}}
\!\left(\mathbf O_{B_i}^{\tau-1,\tau}\right),
\end{aligned}
\label{eq:odom_context_projection}
\end{equation}
where the shared projection $\mathbf W^{\mathrm{odom}}$ maps each 7-D pose vector to half the context-feature dimension. For a fixed map reference, the reference motion is the identity transformation, vectorized using the same convention. The first context layer is then propagated as
\begin{equation}
\begin{aligned}
\tilde{\mathbf c}^{1,t-1}_{v,k}
&=
\mathbf c^{1,t-1}_{v,k}
+
\mathbf o^t_v,
\\
\tilde{\mathbf c}^{\ell,t-1}_{v,k}
&=
\mathbf c^{\ell,t-1}_{v,k},\qquad \ell=2,\ldots,L_c.
\end{aligned}
\label{eq:odom_context_injection}
\end{equation}
Let $\widetilde{\mathcal C}^{t-1}_{v,k}:=[\tilde{\mathbf c}^{1,t-1}_{v,k},\ldots,\tilde{\mathbf c}^{L_c,t-1}_{v,k}]$ denote the resulting ordered context stack.

For every node, recurrent-context fusion initializes the features passed to graph aggregation as
\begin{equation}
\mathbf z^{t,(0)}_{v,k}
=
\begin{cases}
\displaystyle
\mathcal T_\theta
\left(
\left[
\widetilde{\mathcal C}^{t-1}_{v,k},
\bar{\mathbf z}^{t}_{v,k}
\right]
+
\mathbf E^{\mathrm{slot}}_B
\right)_{\mathrm{last}},
& v\in\mathcal V^t_{\NodeBase},
\\[1mm]
\bar{\mathbf z}^{t}_{v,k},
& v\notin\mathcal V^t_{\NodeBase}
\end{cases},
\label{eq:transformer_context_fusion}
\end{equation}
where $\mathcal T_\theta$ is a Transformer encoder that fuses the $L_c$ historical GRU-layer tokens with the current \NodeBase{} feature through self-attention. The learned slot embedding $\mathbf E^{\mathrm{slot}}_B\in\mathbb R^{(L_c+1)\times d_h}$, shared across \NodeBase{} nodes, identifies these token positions, with $d_h$ denoting the hidden-feature dimension. Graph aggregation uses the current-node output for \NodeBase{} nodes and the encoded features directly for all other node types.

\textbf{Typed graph message passing:} We instantiate the EdgeGAT operator used in SCENE~\cite{scene_egat} with independent parameters for the seven directed geometric relations in Table~\ref{tab:typed_edges}. Each relation-specific operator $\operatorname{EGAT}^{(l)}_{\theta_\rho}$ incorporates edge features into both attention computation and neighbor-message transformation. Let $\rho=\phi_e(u,v)$ denote a directed relation type, $\mathcal N_\rho(v)=\{u\mid (u,v)\in\mathcal E^t,\ \phi_e(u,v)=\rho\}$ the corresponding incoming neighborhood of node $v$, and $\mathcal R_{\mathrm{in}}(v)$ the set of incoming relation types of $v$. Starting from the features initialized by \eqref{eq:transformer_context_fusion}, the layer update is
\begin{equation}
\begin{aligned}
\mathbf m_{v,\rho,k}^{t,(l)}
&=
\operatorname{EGAT}^{(l)}_{\theta_\rho}
\left(
\mathbf z_{v,k}^{t,(l)},
\left\{
\mathbf z_{u,k}^{t,(l)},\mathbf e_{uv}^{t}
\right\}_{u\in\mathcal N_\rho(v)}
\right),\\
\mathbf z_{v,k}^{t,(l+1)}
&=
\mathcal M_{\phi_v(v)}^{(l)}
\left(
\operatorname{Agg}_{\rho\in\mathcal R_{\mathrm{in}}(v)}
\mathbf m_{v,\rho,k}^{t,(l)}
\right),
\end{aligned}
\label{eq:egat_update}
\end{equation}
where $\mathbf e_{uv}^{t}$ is the encoded edge feature, $\mathbf m_{v,\rho,k}^{t,(l)}$ is the message aggregated through relation channel $\rho$, $\theta_\rho\subset\theta$ is its independently learned parameter subset, and $\mathcal M_{\phi_v(v)}^{(l)}$ is the destination-type MLP. After $L_g$ layers, the expressive node representations $\mathbf z_{v,k}^{t,(L_g)}$ encode the current graph evidence required for recurrent-state updating and output prediction.

\textbf{Context update and output decoding:} Using the representation produced after $L_g$ EdgeGAT layers, a stacked GRU updates the context of each \NodeBase{} node,
\begin{equation}
\mathcal C^{t}_{v,k}
=
\operatorname{GRU}_\phi
\left(
\widetilde{\mathcal C}^{t-1}_{v,k},
\mathbf z^{t,(L_g)}_{v,k}
\right),
\label{eq:base_step_fusion}
\end{equation}
where $\mathcal C^{t}_{v,k}$ comprises the $L_c$ updated GRU states, retained at the same window slot and noise level $s_k$ for the next update.

For base node $B_i^\tau$ and tag node $T_{i,m}^\tau$, separate prediction heads directly decode clean states and diagonal covariances,
\begin{equation}
\begin{aligned}
\left({}^{\mathcal F^\tau}\widehat{\mathbf P}^{\tau}_{B_i,0,k},
\widehat{\boldsymbol\Sigma}^{\tau}_{k,B_i}\right)
&=
\operatorname{Head}_B(\mathcal C^{t}_{v,k}),
\\
\left({}^{\mathcal F^\tau}\widehat{\mathbf t}^{\tau}_{T_{i,m},0,k},
\widehat{\boldsymbol\Sigma}^{\tau}_{k,T_{i,m}}\right)
&=
\operatorname{Head}_T
\left(
\mathbf z^{t,(L_g)}_{T_{i,m}^\tau,k}
\right).
\end{aligned}
\label{eq:denoising_heads}
\end{equation}
The base and tag heads predict 6-DoF poses and 3-D positions with 6-D and 3-D diagonal covariances, respectively. Their combined outputs form $\hat X^t_{0,k}$ and $\widehat{\boldsymbol\Sigma}^t_k$ in \eqref{eq:graph_denoiser}.

\subsection{Graph-conditioned Bearing Association}
\label{sec:bearing_association}
AnyAmber++ infers partial one-to-one correspondences between candidate \NodeBase{} nodes and anonymous bearings using graph features and raw bearings. The resulting soft dustbin-augmented transport plan accommodates unmatched elements and supports association supervision. Sparse matches extracted from this plan supply confidence-weighted bearing factors for geometry-guided inference.

\textbf{Graph-conditioned matching features:} At online update $t$ and physical frame $\tau\in\mathcal W^t$, let $B_i^\tau$, $i\in\mathcal I^\tau$, denote the $N_B^\tau:=|\mathcal I^\tau|$ candidate \NodeBase{} nodes. Let $B_r^\tau$ denote the \NodeRef{} node of reference robot $r$ and $q\in\{1,\ldots,Q^\tau\}$ index the valid bearing slots. The association branch concatenates each candidate's final EdgeGAT representation $\mathbf z_{B_i^\tau,k}^{t,(L_g)}$ with the projected \NodeRef{} feature $\mathbf h_{\NodeRef}^{t,\tau}$, independently embeds each raw bearing, and computes pairwise matching scores $S^{t,\tau}_{k,i,q}$ as
\begin{equation}
\begin{aligned}
\mathbf h_{\NodeRef}^{t,\tau}
&=
\mathbf W^{\mathrm{node}}_{\NodeRef}\mathbf f^t_{B_r^\tau},
\\
\mathbf h_{i,k}^{t,\tau,\mathrm{cand}}
&=
\mathcal M_\theta^{\mathrm{cand}}
\left(
\mathbf z_{B_i^\tau,k}^{t,(L_g)}
\,\Vert\,
\mathbf h_{\NodeRef}^{t,\tau}
\right),
\\
\mathbf h_q^{\mathrm{bear},\tau}
&=
\mathcal M_\theta^{\mathrm{bear}}
\left(
{}^{\mathcal F^\tau}\mathbf b_q^\tau
\right),
\\
S^{t,\tau}_{k,i,q}
&=
\frac{
(\mathbf h_{i,k}^{t,\tau,\mathrm{cand}})^\top
\mathbf h_q^{\mathrm{bear},\tau}
}{\sqrt{d_h}},
\end{aligned}
\label{eq:matching_features}
\end{equation}
where $\mathcal M_\theta^{\mathrm{cand}}$ and $\mathcal M_\theta^{\mathrm{bear}}$ map the concatenated candidate--reference representation and the raw bearing observation into a shared $d_h$-dimensional matching space. The resulting score matrix $\mathbf S_k^{t,\tau}=[S^{t,\tau}_{k,i,q}]\in\mathbb R^{N_B^\tau\times Q^\tau}$ contains the pairwise compatibility scores between all candidate bases and valid bearings in that frame.

\textbf{Partial assignment and bearing guidance:} To represent unmatched candidates and detections, we augment the score matrix with a learnable dustbin logit $\zeta_{\mathrm{bin}}$ and normalize it in log space:
\begin{equation}
\begin{aligned}
\tilde{\mathbf S}_k^{t,\tau}
&=
\begin{bmatrix}
\mathbf S_k^{t,\tau}
& \zeta_{\mathrm{bin}}\mathbf 1_{N_B^\tau}\\
\zeta_{\mathrm{bin}}\mathbf 1_{Q^\tau}^{\top}
& \zeta_{\mathrm{bin}}
\end{bmatrix},
\\
\bar{\boldsymbol\Gamma}_k^{t,\tau}
&=
\exp\!\left[
\operatorname{LogSinkhorn}_{N_{\mathrm{SK}}}
\left(\tilde{\mathbf S}_k^{t,\tau}\right)
\right].
\end{aligned}
\label{eq:sinkhorn}
\end{equation}
The $N_{\mathrm{SK}}$ normalization iterations enforce unit marginals for ordinary rows and columns, with dustbin row and column marginals $Q^\tau$ and $N_B^\tau$, respectively. The last row and column of $\bar{\boldsymbol\Gamma}_k^{t,\tau}$ represent unmatched bearings and \NodeBase{} nodes, respectively, and $\boldsymbol\Gamma_k^{t,\tau}$ denotes its physical, non-dustbin block. Independent per-frame matching yields the window output $\bar{\boldsymbol\Gamma}_k^t=\{\bar{\boldsymbol\Gamma}_k^{t,\tau}\}_{\tau\in\mathcal W^t}$ in \eqref{eq:graph_denoiser}. During training, conditioning on the sampled diffusion level $s$ gives $\bar{\boldsymbol\Gamma}_s^{t,\tau}$ for the association loss in Sec.~\ref{sec:training_losses}.

For geometric guidance, mutual row--column maxima in the non-dustbin transport block define a partial matching weighted by the corresponding transport scores,
\begin{equation}
\begin{aligned}
q_i^\star
&=
\underset{1\le q\le Q^\tau}{\arg\max}\;
\Gamma^{t,\tau}_{k,i,q},\\
\pi_k^{t,\tau}(i)
&=
\begin{cases}
q_i^\star,
&
i=\underset{j\in\mathcal I^\tau}{\arg\max}\;
\Gamma^{t,\tau}_{k,j,q_i^\star},\\
\varnothing, & \text{otherwise},
\end{cases}\\
\omega^{t,\tau}_{k,i,q}
&=
\Gamma^{t,\tau}_{k,i,q}\,
\mathbb I\!\left[q=\pi_k^{t,\tau}(i)\right],
\end{aligned}
\end{equation}
where $\omega^{t,\tau}_{k,i,q}$ instantiates the generic weight $\omega^\tau_{i,q}$ in \eqref{eq:bearing_energy}.
%
\begin{table*}[!t]
\caption{Pre-training corpus (left) and representative real-world pre-training and evaluation scenes (right)}
\label{tab:pretraining_datasets}
\noindent
\begin{minipage}[t]{0.813\textwidth}
\vspace{0pt}
\centering
\footnotesize
\renewcommand{\arraystretch}{1.08}
\setlength{\tabcolsep}{1.1pt}
\begin{tabular}{@{}ccccccc@{\hspace{3.8pt}}c@{\hspace{3.8pt}}c@{\hspace{3.8pt}}c@{\hspace{3.8pt}}cc@{}}
\toprule
\multirow{2}{*}{Setting} & \multirow{2}{*}{Dataset} & \multirow{2}{*}{Domain} & \multirow{2}{*}{Motion} & \multicolumn{3}{c}{Data volume} & \multicolumn{4}{c}{Topology} & \multirow{2}{*}{Area (m)} \\
\cmidrule(lr){5-7}\cmidrule(lr){8-11}
& & & & Scenes & Sequences & Frames & Robots & Tags & Anchors & Bearing & \\
\midrule
\multirow{8}{*}{\begin{tabular}[c]{@{}c@{}}Single\\Robot\end{tabular}}
& \multirow{2}{*}{Cubic-anchor} & \multirow{2}{*}{Sim.} & Circular & \multirow{2}{*}{32} & 640 & 60,800 & \multirow{2}{*}{1} & \multirow{2}{*}{$1\sim4$} & \multirow{2}{*}{$1\sim8$} & \multirow{2}{*}{---} & \multirow{2}{*}{$20 \times 20 \times 2$} \\
& & & Random & & 640 & 60,800 & & & & & \\
\cmidrule[0.35pt](lr){2-12}
& \multirow{3}{*}{Hori-anchor} & \multirow{3}{*}{Sim.} & Circular & \multirow{3}{*}{33} & 640 & 60,800 & \multirow{3}{*}{1} & \multirow{3}{*}{$1\sim4$} & \multirow{3}{*}{$1\sim8$} & \multirow{3}{*}{---} & \multirow{3}{*}{$70 \times 12 \times 2$} \\
& & & Random & & 640 & 60,800 & & & & & \\
& & & Square & & 20 & 1,900 & & & & & \\
\cmidrule[0.35pt](lr){2-12}
& Corridor & Real & Straight & 1 & 1 & 23 & 1 & 4 & 4 & --- & $50 \times 4 \times 1$ \\
\cmidrule[0.35pt](lr){2-12}
& Outdoor & Real & Straight & 1 & 1 & 158 & 1 & 4 & 4 & --- & $40 \times 4 \times 3$ \\
\cmidrule[0.35pt](lr){2-12}
& Tunnel & Real & Arc & 1 & 11 & 3,367 & 1 & 4 & 36 & --- & $330 \times 60 \times 3$ \\
\midrule
\multirow{4}{*}{\begin{tabular}[c]{@{}c@{}}Multi\\Robot\end{tabular}} & Unstructured & Sim. & Random & 18 & 720 & 71,280 & $3\sim8$ & $1\sim4$ & --- & $\checkmark$ & $20 \times 20 \times 2$ \\
\cmidrule[0.35pt](lr){2-12}
& \multirow{3}{*}{Structured} & \multirow{3}{*}{Sim.} & Elliptic & \multirow{3}{*}{27} & 270 & 26,730 & \multirow{3}{*}{$2\sim8$} & \multirow{3}{*}{$1\sim6$} & \multirow{3}{*}{---} & \multirow{3}{*}{$\checkmark$ / ---} & \multirow{3}{*}{$20 \times 20 \times 2$} \\
& & & Smooth Turning & & 270 & 26,730 & & & & & \\
& & & Abrupt Turning & & 270 & 26,730 & & & & & \\
\midrule
\textbf{Total} & \textbf{All} & \textbf{Sim. + Real} & \textbf{Mixed} & \textbf{113} & \textbf{4,123} & \textbf{400,118} & {\boldmath$1\sim8$} & {\boldmath$1\sim6$} & {\boldmath$0\sim36$} & \textbf{\boldmath$\checkmark$ / ---} & \textbf{Varies} \\
\bottomrule
\end{tabular}
\end{minipage}\hfill%
\begin{minipage}[t]{0.18\textwidth}
\vspace{0pt}
\includegraphics[width=\linewidth]{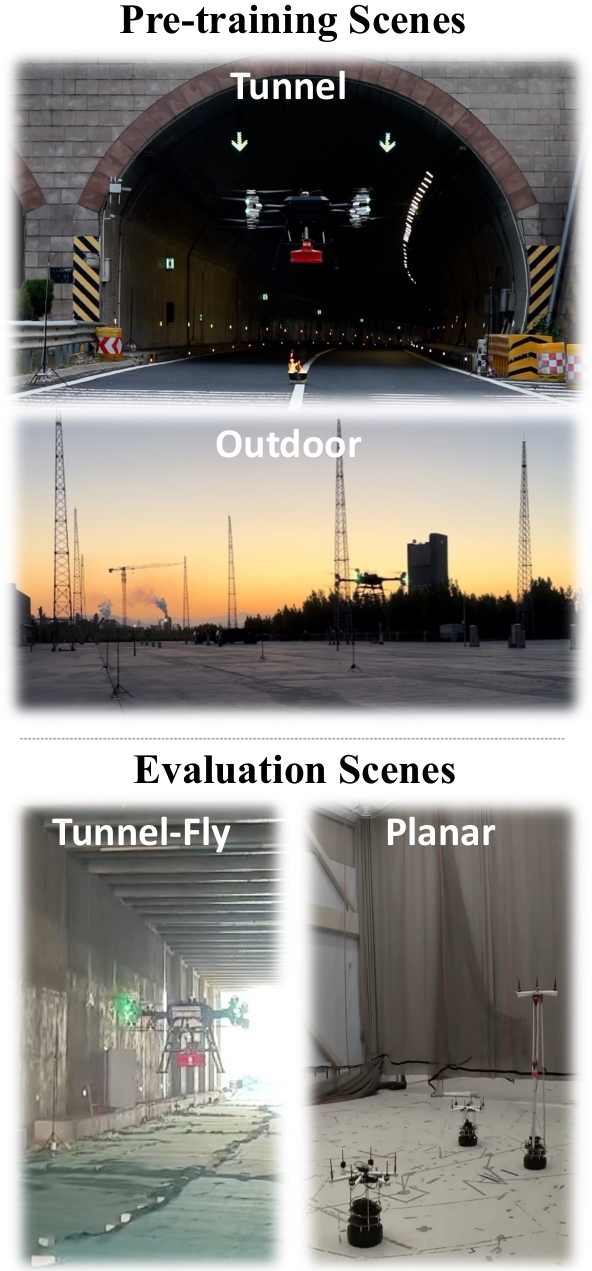}
\end{minipage}
\end{table*}

\section{AnyAmber++: Training and Online Inference}
\label{sec:training_online_inference}

\subsection{Unified Pre-training Data Preparation}
\label{sec:pretraining_data_preparation}
For joint pre-training across heterogeneous sensing domains and task topologies, we construct a dataset spanning simulated and real-world environments and diverse single- and multi-robot localization configurations. The corpus contains 113 scenes, 4,123 sequences, and 400,118 frames (Table~\ref{tab:pretraining_datasets}).

Recurrent training on this corpus requires \NodeBase{} context slots to remain aligned across neighboring windows. We therefore retain trajectory segments with stable topology, enforcing the continuity threshold on successive timestamp gaps. Each segment is represented as an ordered sequence of overlapping $K$-frame graphs for recurrent rollout (Sec.~\ref{sec:rollout_training}).

To improve GPU memory utilization and training parallelism, we adapt micro-batch sizes to graph scale under a common node budget. We group these sequences into structurally compatible buckets with the signature $\boldsymbol{s}(\mathcal G)=(n_{\NodeRef},n_{\NodeBase},n_{\NodeMoving},\ell_{\mathrm{bear}})$, where $\ell_{\mathrm{bear}}\in\{0,1\}$ distinguishes fixed candidate-slot and bearing-free layouts. Each micro-batch is drawn from one bucket, and all buckets train the same model parameters. The node cost and micro-batch size for bucket $\boldsymbol{s}$ are
\begin{equation}
\begin{aligned}
C_{\boldsymbol{s}}
&=
\max_{q\in\mathcal D_{\boldsymbol{s}}}
\max_{g\in q}
\sum_{v\in\{\NodeRef,\NodeBase,\NodeMoving,\NodeFixed\}}
n_v(g),
\\
B_{\boldsymbol{s}}
&=
\min\!\left(
B_{\max},
\max\!\left[
1,
\left\lfloor
\frac{N_{\mathrm{budget}}}{\max(C_{\boldsymbol{s}},1)}
\right\rfloor
\right]
\right),
\end{aligned}
\label{eq:pretraining_dynamic_batch}
\end{equation}
where $C_{\boldsymbol{s}}$ is the maximum node count of a sequence element in the bucket, $B_{\max}$ is the global micro-batch cap, and $N_{\mathrm{budget}}$ is the node budget.

\subsection{Training Objectives}
\label{sec:training_losses}
We train the model using bidirectional bearing matching and clean-state supervision with uncertainty calibration, adding context regularization only for the explicit-prior variants.
\begin{equation}
\mathcal L_{\mathrm{train}}
=
\mathcal L_{\mathrm{match}}
+
\mathcal L_{\mathrm{state}}
+
\mathcal L_{\mathrm{ctx}}.
\label{eq:training_objective}
\end{equation}

\textbf{Matching objective:} For each $\tau\in\mathcal W^t$, let $y_i^\tau$ denote the ground-truth bearing index for candidate $i\in\mathcal I^\tau$ and $\bar y_q^\tau$ the ground-truth candidate index for bearing $q$. At the sampled training diffusion level $s$, the bidirectional matching loss is
\begin{equation}
\begin{aligned}
\mathcal L_{\mathrm{match}}
&=
-\lambda_M\sum_{\tau\in\mathcal W^t}
\Biggl[
\frac{1}{N_B^\tau}
\sum_{i\in\mathcal I^\tau}
\log \bar\Gamma^{t,\tau}_{s,i,y_i^\tau}
\\[-0.2em]
&\hspace{3.1em}+
\frac{1}{Q^\tau}
\sum_{q=1}^{Q^\tau}
\log \bar\Gamma^{t,\tau}_{s,\bar y_q^\tau,q}
\Biggr].
\end{aligned}
\label{eq:matching_loss}
\end{equation}
The first term supervises candidate-to-bearing assignments and the second supervises bearing-to-candidate assignments, while unmatched elements select the corresponding dustbin entry. The two terms are evaluated as masked means over valid candidates and bearings, and frames without association labels do not contribute to this objective.

\textbf{State objective:} We adopt an $X_0$-prediction parameterization and directly supervise the predicted clean state for localization accuracy and uncertainty calibration. Let $\mathcal V_{B,\mathrm{pos}}$, $\mathcal V_{B,\mathrm{rot}}$, and $\mathcal V_{T,\mathrm{pos}}$ denote the valid supervision sets for base position, base rotation, and tag position, respectively. The state objective combines the mean prediction loss $\mathcal L_{\mathrm{mean}}$ with a covariance-aware likelihood term $\mathcal L_{\mathrm{ML}}$,
\begin{equation}
\begin{aligned}
\mathcal L_{\mathrm{state}}
&=
\mathcal L_{\mathrm{mean}}
+
\lambda_{\mathrm{ML}}\mathcal L_{\mathrm{ML}},
\\
\mathcal L_{\mathrm{mean}}
&=
\lambda_{B,\mathrm{pos}}\mathcal L_{B,\mathrm{pos}}
+
\lambda_{B,\mathrm{rot}}\mathcal L_{B,\mathrm{rot}}
+
\lambda_{T,\mathrm{pos}}\mathcal L_{T,\mathrm{pos}},
\\
\mathcal L_{B,\mathrm{pos}}
&=
\frac{1}{|\mathcal V_{B,\mathrm{pos}}|}
\sum_{(i,\tau)\in\mathcal V_{B,\mathrm{pos}}}
\left\|
{}^{\mathcal F^\tau}\widehat{\mathbf t}^{\tau}_{B_i,0,s}
-
{}^{\mathcal F^\tau}\mathbf t^{\tau}_{B_i}
\right\|_2^2,
\\
\mathcal L_{B,\mathrm{rot}}
&=
\frac{1}{4|\mathcal V_{B,\mathrm{rot}}|}
\sum_{(i,\tau)\in\mathcal V_{B,\mathrm{rot}}}
\bigl\|
\kappa({}^{\mathcal F^\tau}\widehat{\mathbf q}^{\tau}_{B_i,0,s})
-
\kappa({}^{\mathcal F^\tau}\mathbf q^{\tau}_{B_i})
\bigr\|_2^2,
\\
\mathcal L_{T,\mathrm{pos}}
&=
\frac{1}{|\mathcal V_{T,\mathrm{pos}}|}
\sum_{(i,m,\tau)\in\mathcal V_{T,\mathrm{pos}}}
\left\|
{}^{\mathcal F^\tau}\widehat{\mathbf t}^{\tau}_{T_{i,m},0,s}
-
{}^{\mathcal F^\tau}\mathbf t^{\tau}_{T_{i,m}}
\right\|_2^2,
\end{aligned}
\label{eq:state_loss}
\end{equation}
where $\kappa(\cdot)$ selects the quaternion representative with nonnegative scalar part, resolving the sign ambiguity before Euclidean supervision. The rotation set $\mathcal V_{B,\mathrm{rot}}$ contains only bases for which rotation is observable and supervised, and a loss component is omitted when its valid set is empty.

The likelihood term covers the same three state components. Define $\mathcal K_{\mathrm{state}}=\{(B,\mathrm{pos}),(B,\mathrm{rot}),(T,\mathrm{pos})\}$, and let $\mathbf e_{c,j}$ and $\widehat{\boldsymbol\Sigma}_{c,j}$ denote the prediction error and diagonal covariance of valid element $j\in\mathcal V_c$ for component $c\in\mathcal K_{\mathrm{state}}$. We use
\begin{equation*}
\mathcal L_{\mathrm{ML}}
=
\sum_{c\in\mathcal K_{\mathrm{state}}}
\frac{1}{|\mathcal V_c|}
\sum_{j\in\mathcal V_c}
\left[
\mathbf e_{c,j}^{\top}
\widehat{\boldsymbol\Sigma}_{c,j}^{-1}
\mathbf e_{c,j}
+
\lambda_{\det}
\log\left|\widehat{\boldsymbol\Sigma}_{c,j}\right|
\right].
\end{equation*}
For rotational uncertainty, the error is obtained from a safely normalized quaternion difference and converted to a three-dimensional rotation error.

\begin{algorithm}[!t]
\caption{Recurrent Diffusion Training}
\label{alg:training}
\begin{algorithmic}[1]
\REPEAT
\STATE $\mathcal S_t^J\sim\mathcal D_{\boldsymbol s}$; $\mathcal C^{t-1}\leftarrow\mathbf 0$
\FOR{$j=0,\ldots,J-1$}
\STATE $s_j\sim\mathcal U\{1,\ldots,N_{\mathrm{fwd}}\}$; $\boldsymbol\epsilon_j\sim\mathcal N(\mathbf 0,\mathbf I)$
\STATE $X_{s_j}^{t+j}\leftarrow\sqrt{\bar\alpha_{s_j}}X_0^{t+j}+\sqrt{1-\bar\alpha_{s_j}}\boldsymbol\epsilon_j$
\STATE $\begin{aligned}
\text{Output:}\quad \mathcal O_j &:=(\hat X_{0,s_j}^{t+j},\widehat{\boldsymbol\Sigma}_{s_j}^{t+j},
\bar{\boldsymbol\Gamma}_{s_j}^{t+j},\mathcal C^{t+j})\\
&\leftarrow D_{\theta,\phi}(X_{s_j}^{t+j},s_j;\mathcal G^{t+j},\mathcal C^{t+j-1})
\end{aligned}$
\ENDFOR
\STATE $\mathcal L_{\mathrm{train}}\leftarrow\mathcal L_{\mathrm{train}}(\{\mathcal O_j\}_{j=0}^{J-1},\mathcal S_t^J)$
\STATE $(\theta,\phi)\leftarrow\operatorname{OptStep}((\theta,\phi),\nabla_{\theta,\phi}\mathcal L_{\mathrm{train}})$
\UNTIL{convergence}
\end{algorithmic}
\end{algorithm}

\textbf{Context evolution and regularization:} To balance temporal continuity with adaptation to new observations, we compare task-driven context learning with two explicit transition priors. The random-walk penalty $\mathcal L_{\mathrm{rw}}$ discourages changes between adjacent windows, and $\mathcal L_{\mathrm{odom}}$ penalizes deviations from an odometry-conditioned prediction. Let $\mathcal V_B^t$ contain valid \NodeBase{} slots aligned across adjacent updates under the convention in Sec.~\ref{sec:graph_denoiser}. Denoting their final-layer GRU contexts by $\mathbf c_v^{L_c,t}$, the auxiliary losses are
\begin{equation}
\begin{aligned}
\mathcal L_{\mathrm{ctx}}
&=
\lambda_{\mathrm{rw}}\mathcal L_{\mathrm{rw}}
+
\lambda_{\mathrm{odom}}\mathcal L_{\mathrm{odom}},
\\
\mathcal L_{\mathrm{rw}}
&=
\frac{1}{|\mathcal V_B^t|}
\sum_{v\in\mathcal V_B^t}
\left\|
\mathbf c_v^{L_c,t}
-
\mathbf c_v^{L_c,t-1}
\right\|_2^2,
\\
\widehat{\mathbf c}_v^{L_c,t\mid t-1}
&=
g_\psi\!\left(
\mathbf c_v^{L_c,t-1}
\,\Vert\,
\mathbf o_v^{t}
\right),
\\
\mathcal L_{\mathrm{odom}}
&=
\frac{1}{|\mathcal V_B^t|}
\sum_{v\in\mathcal V_B^t}
\left\|
\mathbf c_v^{L_c,t}
-
\widehat{\mathbf c}_v^{L_c,t\mid t-1}
\right\|_2^2,
\end{aligned}
\label{eq:context_regularization}
\end{equation}
where $g_\psi$ predicts the current context from the preceding context and projected odometry through a lightweight MLP. The penalties act across physical updates with independently sampled diffusion levels. The default configuration sets $\lambda_{\mathrm{rw}}=\lambda_{\mathrm{odom}}=0$, learning context evolution through GRU gating and truncated backpropagation from the overall losses.

\subsection{Recurrent Rollout Training}
\label{sec:rollout_training}
\begin{figure}[!t]
\centering
\includegraphics[width=\columnwidth]{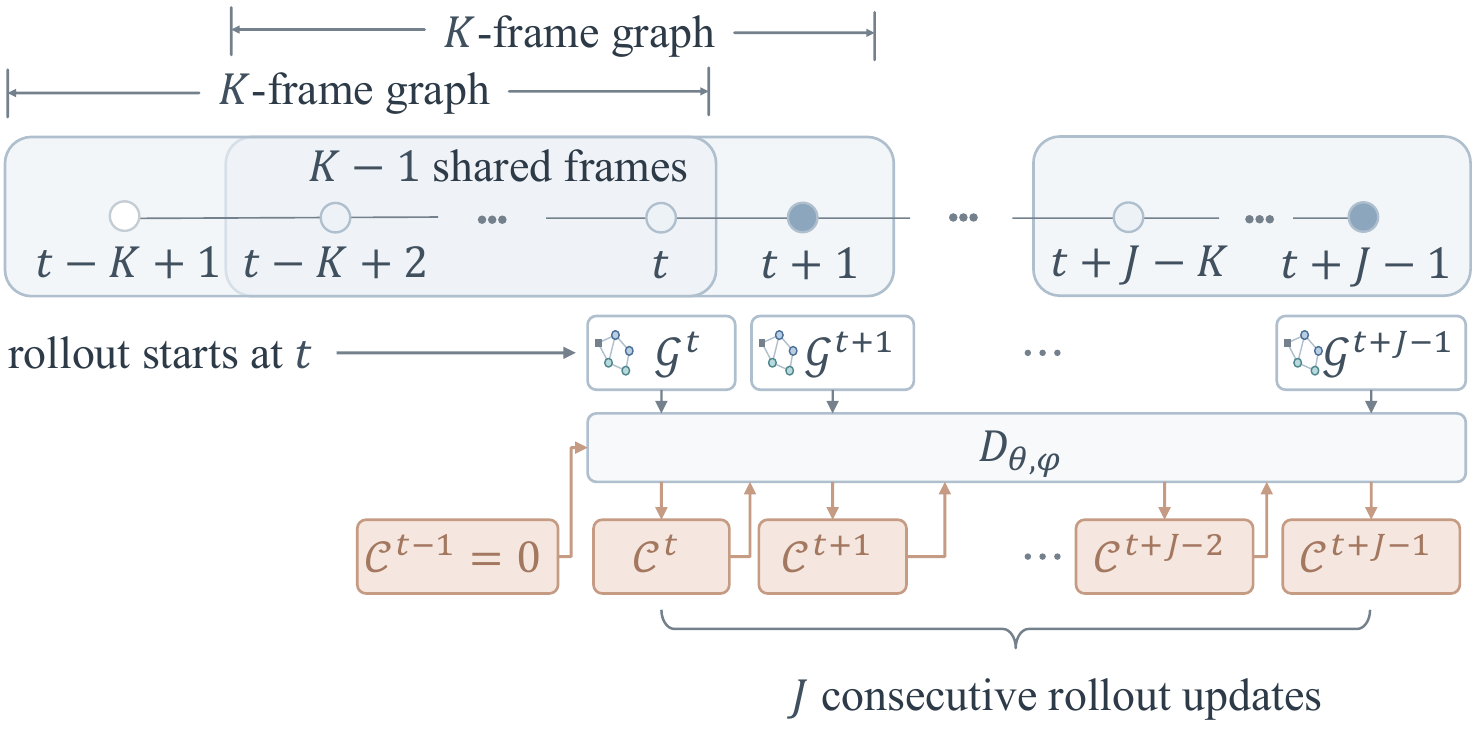}
\caption{Recurrent training over overlapping $K$-frame windows. Each update advances the window by one frame and propagates context, with backpropagation spanning $J$ updates.}
\label{fig:training_rollout}
\end{figure}

Training unrolls the online filter over $J$ consecutive physical updates beginning at update $t$,
\begin{equation*}
\mathcal{S}_t^J
=
\{(\mathcal G^{t+j},\mathbf u^{t+j})\}_{j=0}^{J-1}.
\end{equation*}
Each graph $\mathcal G^{t+j}$ contains the $K$ physical frames ending at $t+j$, and adjacent graphs share $K-1$ frames (Fig.~\ref{fig:training_rollout}). Thus, $K$ is the observation horizon and $J$ the recurrent backpropagation horizon.

The recurrent context of \NodeBase{} nodes is initialized as $\mathcal C^{t-1}=\mathbf 0$ at each rollout boundary and propagated through the $J$ updates. Each update evaluates $D_{\theta,\phi}$ in \eqref{eq:graph_denoiser} at an independently sampled diffusion level $s_j$ (Algorithm~\ref{alg:training}).

\subsection{Online Geometry-guided DDIM Filtering}
\label{sec:guided_reverse_sampling}
\label{sec:online_filtering_algorithm}
Online filtering augments the DDIM transitions in \eqref{eq:ddim_reverse_step} with geometric refinement at selected late steps to improve measurement consistency (Algorithm~\ref{alg:online_bayesian_diffusion_filter}). Let $\mathcal K_g\subseteq\{1,\ldots,N_{\mathrm{rev}}\}$ denote these reverse levels and $\boldsymbol\xi_k^{t,(0)}$ collect the active base-pose components of $X^{t,\mathrm{ddim}}_{s_{k-1}}$. The energy in \eqref{eq:geometry_energy} uses the mutually consistent bearing matches $\mathcal M_k^t$ from Sec.~\ref{sec:bearing_association}, with term-specific residual coefficients and association-weighted bearing constraints. Starting from $\mathbf m_k^{t,(0)}=\mathbf 0$, each inner iteration applies momentum SGD,
\begin{subequations}
\begin{align}
\mathbf m^{t,(j+1)}_k
&=
\mu\mathbf m^{t,(j)}_k
+
\nabla_{\boldsymbol\xi}
U^t_k\!\left(\boldsymbol\xi^{t,(j)}_k;Z^t,\mathbf u^t\right),
\\
\boldsymbol\xi^{t,(j+1)}_k
&=
\Pi_q\!\left(
\boldsymbol\xi^{t,(j)}_k
-
\gamma_g\mathbf m^{t,(j+1)}_k
\right),
\end{align}
\label{eq:guided_reverse_step}
\end{subequations}
where $U^t_k$ denotes the covariance-weighted instance of \eqref{eq:geometry_energy}, $\mu$ is the momentum coefficient, $\gamma_g$ is the refinement step size, and $\Pi_q$ safely normalizes every base quaternion.

After each inner update, tag positions are reconstructed from the refined base poses and known extrinsics in \eqref{eq:ext_energy}, preserving rigid-body consistency. In Algorithm~\ref{alg:online_bayesian_diffusion_filter}, $\operatorname{GGS}(\cdot;U_k^t,\mathcal M_k^t)$ denotes this iterative pose refinement and tag reconstruction.

Online updates begin once $K$ consecutive frames with compatible topology are available. A temporal discontinuity or topology change clears the observation buffer, recurrent context, and warm-up counter before the window is rebuilt.

\subsection{Implementation Details}
\label{sec:implementation_details}
\textbf{Training objective:} We set $\lambda_M=\lambda_{B,\mathrm{pos}}=\lambda_{B,\mathrm{rot}}=\lambda_{T,\mathrm{pos}}=1$, $\lambda_{\mathrm{ML}}=0.1$, and $\lambda_{\det}=0.04$. The default configuration uses $\lambda_{\mathrm{rw}}=\lambda_{\mathrm{odom}}=0$.

\textbf{Bearing association:} The graph-conditioned association module estimates a dustbin-augmented transport plan using $N_{\mathrm{SK}}=100$ log-domain Sinkhorn iterations.

\textbf{Hardware:} All learning-based methods are trained on a single NVIDIA RTX 3090 GPU, and all methods are evaluated on the same laptop with an NVIDIA RTX 4060 Laptop GPU.

\begin{algorithm}[!t]
\caption{Online Geometry-guided DDIM Filtering}
\label{alg:online_bayesian_diffusion_filter}
\begin{algorithmic}[1]
\REQUIRE Window observations $(Z^t,\mathbf u^t)$ and context $\mathcal C^{t-1}$
\STATE $\mathcal C^{t-1}\leftarrow\mathbf 0$ at initialization or reset
\STATE $\mathcal W^t\leftarrow\{t-K+1,\ldots,t\}$
\STATE $\mathcal G^t\leftarrow\operatorname{Graph}(Z^t,\mathbf u^t;\mathcal W^t)$
\STATE $X^t_{s_{N_{\mathrm{rev}}}}\sim\mathcal N(\mathbf 0,\mathbf I)$
\FOR{$k=N_{\mathrm{rev}},\ldots,1$}
\STATE $(\hat X^t_{0,k},\widehat{\boldsymbol\Sigma}^t_k,\bar{\boldsymbol\Gamma}^t_k,\mathcal C_k^t)
\leftarrow D_{\theta,\phi}(X^t_{s_k},s_k;\mathcal G^t,\mathcal C_k^{t-1})$
\STATE $\mathcal M_k^t\leftarrow\operatorname{Match}(\bar{\boldsymbol\Gamma}_k^t)$
\STATE $\widehat{\boldsymbol\epsilon}^t_k\leftarrow
(X^t_{s_k}-\sqrt{\bar\alpha_{s_k}}\hat X^t_{0,k})/\sqrt{1-\bar\alpha_{s_k}}$
\STATE $\begin{aligned}
X^{t,\mathrm{ddim}}_{s_{k-1}}\leftarrow{}&
\sqrt{\bar\alpha_{s_{k-1}}}\hat X^t_{0,k}
+\sqrt{1-\bar\alpha_{s_{k-1}}-\sigma_k^2}\widehat{\boldsymbol\epsilon}^t_k\\
&+\sigma_k\boldsymbol\epsilon_k
\end{aligned}$
\STATE $X^t_{s_{k-1}}\leftarrow
\begin{cases}
\operatorname{GGS}(X^{t,\mathrm{ddim}}_{s_{k-1}};U_k^t,\mathcal M_k^t), & k\in\mathcal K_g,\\
X^{t,\mathrm{ddim}}_{s_{k-1}}, & \text{otherwise}
\end{cases}$
\ENDFOR
\STATE $(\hat X^t,\mathcal C^t)\leftarrow(X^t_{s_0},\{\mathcal C_k^t\}_{k=1}^{N_{\mathrm{rev}}})$
\RETURN $\hat x^t\leftarrow\operatorname{Terminal}(\hat X^t)$ after warm-up
\end{algorithmic}
\end{algorithm}
\section{Experiments}

We evaluate prior-free localization across configurations, the contributions of recurrent memory and geometric guidance, and adaptation with limited scene data. We also examine recovery in a real-world failure case and localization feedback in closed-loop simulations (see the supplementary video).

\subsection{Experimental Settings}
\label{sec:experimental_settings}

\textbf{Tasks and evaluation scenes.} All evaluation scenes are unseen during pre-training and excluded from the joint corpus in Table~\ref{tab:pretraining_datasets}. The benchmark covers single- and multi-robot localization with single- and multi-tag configurations. Both settings include simulated and real-world scenes, with multi-robot localization evaluated with and without anonymous bearings.

\textbf{Baselines.} For the main comparison, all learning-based methods, including AnyAmber++, are jointly pre-trained across localization tasks and fine-tuned using one trajectory from each target scene. We compare against six baselines:
\begin{itemize}
    \item \textbf{EKF.} The extended Kalman filter recursively combines odometry-based state prediction with linearized measurement updates to estimate the robot state.
    \item \textbf{Annealed RM-PF.} Annealed resample-move particle filtering represents the filtering belief with a population of weighted pose hypotheses. We use 4,000 particles in both the main benchmark and temporal comparison.
    \item \textbf{PGO.} Pose-graph optimization estimates robot poses through nonlinear least-squares optimization of geometric constraints and pose priors.
    \item \textbf{AnyAmber}~\cite{anyamber} combines heterogeneous graph attention and learned ranging correction with differentiable PGO for single- and multi-robot localization.
    \item \textbf{DnDFilter-EGAT}~\cite{wan_dnd_filter} conditions a diffusion update on a single predicted state and encoded observations.
    \item \textbf{DiffPF-EGAT}~\cite{wan_diffpf} conditions diffusion-based posterior sampling on propagated particles and observations.
\end{itemize}
Both diffusion baselines use EGAT observation encoding on the unified graph for joint pre-training and retain their respective recursion and diffusion updates.

\textbf{Pose initialization.} In the main comparison, the prior-dependent baselines (EKF, PGO, and AnyAmber) initialize from a supplied pose, and Annealed RM-PF initializes a particle distribution. \emph{GT} uses the ground-truth pose. \emph{Noisy Small} adds Gaussian translation and rotation perturbations with standard deviations of $2$~m per axis and $30^\circ$, respectively. For Annealed RM-PF, these poses center Gaussian particle distributions with fixed spread. \emph{Noisy Large} uses uniformly sampled translations and random orientations, with global particle initialization for Annealed RM-PF. Initialization occurs at sequence starts or resets, followed by odometry-based propagation and measurement updates. The diffusion-based methods (DnDFilter-EGAT, DiffPF-EGAT, and AnyAmber++) use \emph{None}, initializing reverse diffusion from Gaussian noise to generate pose hypotheses through conditional denoising.

\textbf{Evaluation Metrics.} We report RMSE of robot-base position and orientation, using 3-D Euclidean distance in meters and geodesic rotation error in degrees. Rotation is omitted for single-robot single-tag localization, whose geometry does not constrain orientation. Errors are expressed in the map frame for single-robot localization and the instantaneous reference-robot frame for multi-robot localization. For the main benchmark and initialization-sensitivity study, we exclude the first five frames of each continuous segment as a common evaluation warm-up for all methods. This limits the influence of initialization transients while keeping the evaluation interval consistent across methods.

\subsection{Initialization Robustness and Temporal Recovery}
\label{sec:init_temporal}

\subsubsection{Evolution of pose hypotheses}
\begin{figure}[!t]
\centering
\includegraphics[width=\columnwidth]{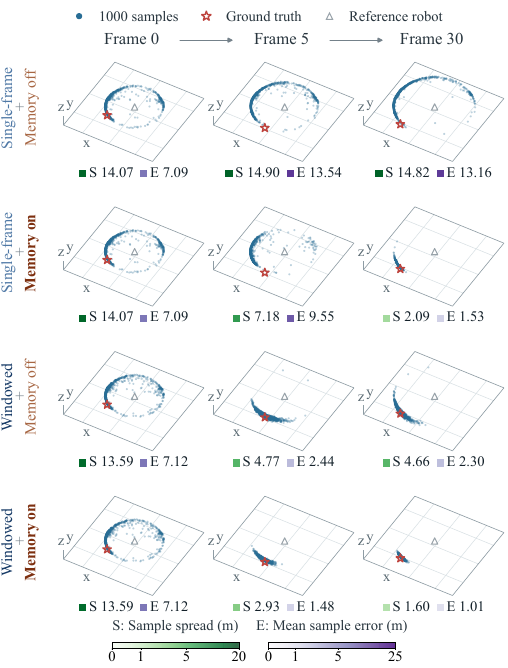}
\caption{Diffusion samples with single-frame or windowed observations and recurrent memory off or on. Each panel shows 1,000 samples. Sample spread ($S$) is the 90th-percentile sample radius about the mean, and mean sample error ($E$) is the average Euclidean distance of samples to ground truth.}
\label{fig:diff_samples_distri}
\end{figure}

To examine how diffusion, short observation windows, and recurrent memory shape pose hypotheses under range ambiguity and underdetermined geometric constraints, we visualize diffusion samples in a simulated two-robot range-only scene. We use the same pretrained weights without fine-tuning or geometry-guided sampling (GGS), comparing single-frame observations and three-frame windows with memory off or on (Fig.~\ref{fig:diff_samples_distri}). Memory off resets the recurrent context before each online update.

\begin{figure}[!t]
\centering
\includegraphics[width=\columnwidth]{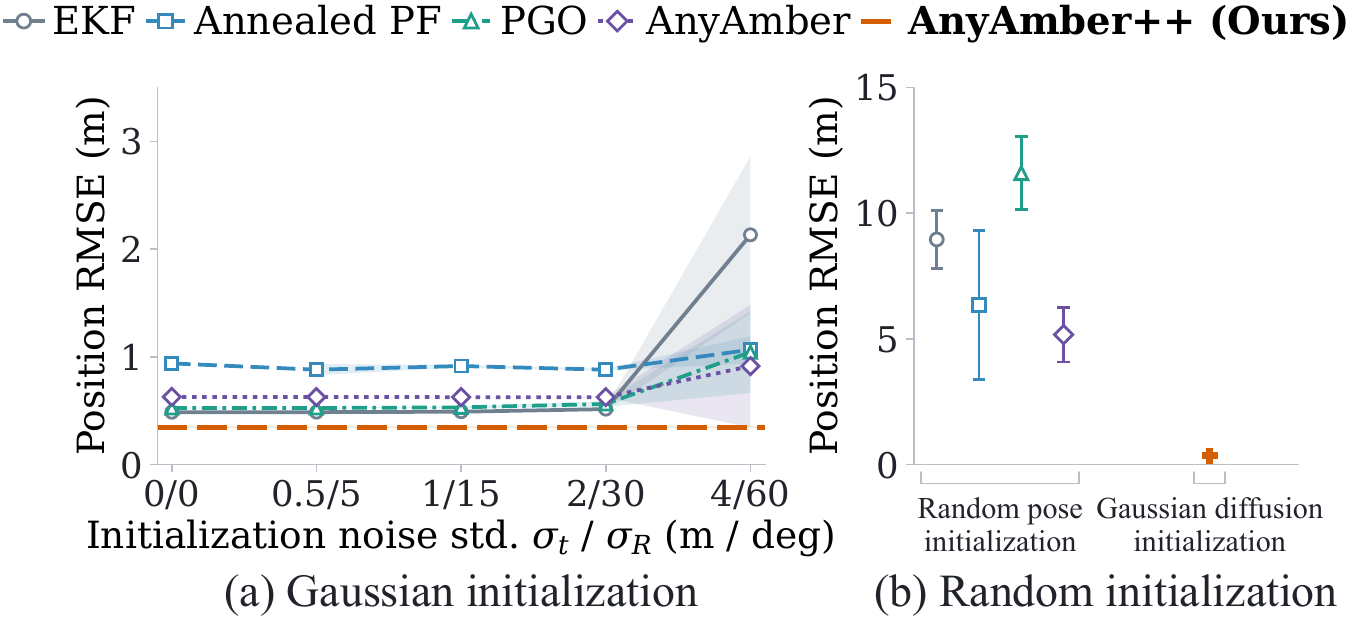}
\caption{Initialization sensitivity in multi-robot localization. (a) Independent zero-mean Gaussian perturbations, with $\sigma_t\,/\,\sigma_R$ denoting per-component translation and rotation-vector standard deviations in $\mathrm{m}\,/\,\mathrm{deg}$. (b) Random initialization, using Haar-distributed rotations for Annealed RM-PF and sampled XYZ Euler angles for other baselines. Curves and markers show mean per-trial position RMSE; shading and error bars indicate sample standard deviations. Each condition uses five trials, except zero-noise baselines (one trial).}
\label{fig:init_sensitivity}
\par\medskip
\centering
\includegraphics[width=\columnwidth]{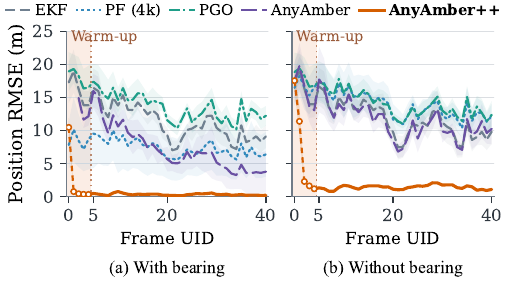}
\caption{Temporal recovery in a five-robot sequence with one tag per robot, using (a) range and anonymous-bearing measurements and (b) range-only measurements. Curves and bands show the mean and standard deviation over 5 repeated trials.}
\label{fig:temporal_convergence}
\end{figure}

\textbf{Representing geometric ambiguity with diffusion.} Diffusion can represent complex, multimodal pose posteriors through diverse, geometry-structured hypotheses. These hypotheses approximate the geometrically plausible pose region when range-only constraints are underdetermined. For example, in the single-frame, memory-off case, samples form an approximately annular distribution around the reference robot, with ground truth near this region. This pattern captures the directional ambiguity of range measurements and illustrates non-Gaussian pose uncertainty.

\textbf{Constraining hypotheses with a short window.} A short observation window jointly constrains pose hypotheses using multi-frame measurements and inter-frame motion. With memory off, windowed graphs yield smaller sample spread and mean sample error than single-frame graphs by frame 5. The short-horizon window reduces geometric ambiguity through local temporal evidence even without persistent memory.

\textbf{Accumulating evidence through recurrent memory.} Recurrent memory carries accumulated evidence beyond the current observation window, allowing successive updates to refine pose hypotheses. For both single-frame and windowed observations, enabling memory progressively concentrates samples near ground truth. At frame 30, enabling memory in the windowed setting reduces sample spread and mean sample error by approximately $66\%$ and $56\%$, respectively. The joint decrease shows that accumulated context improves both sample concentration and proximity to the true position.

\subsubsection{Initialization sensitivity}
To assess dependence on initial pose information, Fig.~\ref{fig:init_sensitivity} compares baselines under Gaussian-perturbed and random initialization. AnyAmber++ provides the same reference results in both conditions, with reverse diffusion initialized from Gaussian noise.

A sufficiently accurate initial pose provides a plausible configuration that subsequent measurements can refine, explaining why several baselines approach AnyAmber++ under mild perturbations. The largest Gaussian perturbation markedly increases EKF error (Fig.~\ref{fig:init_sensitivity}(a)). Under random initialization, baseline position RMSEs reach approximately $5$--$12$~m, well above the sub-meter AnyAmber++ reference (Fig.~\ref{fig:init_sensitivity}(b)). AnyAmber++ conditions pose generation from noise on accumulated temporal evidence in recurrent context, supporting recovery when initialization provides little information about the correct configuration.

\subsubsection{Temporal recovery}
Fig.~\ref{fig:temporal_convergence} compares recovery with and without anonymous bearings for five robots carrying one tag each. The baselines use random initialization, and AnyAmber++ initializes diffusion from Gaussian noise.

In this single-tag setting, single-frame ranges admit multiple relative-pose configurations that correctly associated bearings can help distinguish. Even without bearings, AnyAmber++ accumulates geometric evidence from successive robot configurations in recurrent context, allowing information beyond the observation window to constrain newly generated pose hypotheses. In the illustrated sequence, AnyAmber++ rapidly settles within a few warm-up frames and maintains substantially lower error than the baselines during subsequent updates.


\begin{table*}[!t]
\caption{Online localization accuracy}
\label{tab:main_localization_accuracy}
\centering
\footnotesize
\renewcommand{\arraystretch}{1.05}
\setlength{\tabcolsep}{1.8pt}
\setlength{\fboxsep}{1.6pt}
\def\rmsestat#1#2{$#1\mathord{\pm}#2$}
\def\bestscalar#1{$\mathbf{#1}$}
\def\bestrmse#1#2{$\boldsymbol{#1\mathord{\pm}#2}$}
\def\secondscalar#1{$\underline{#1}$}
\def\secondrmse#1#2{$\underline{#1\mathord{\pm}#2}$}
\def\scenariohead#1{\raisebox{0.5em}{#1}}
\def\initlabel#1{\makebox[4.3em][c]{\strut #1}}
\def\initstack#1#2{\makebox[4.3em][c]{\shortstack[c]{#1\\#2}}}
\begin{tabular}{@{}llccccccccc@{}}
\multicolumn{11}{c}{\textbf{(a) Position RMSE (m)}}\\[2pt]
\toprule
\multirow[c]{3}{*}{\initlabel{Init.}} &
\multirow[c]{3}{*}{Method} &
\multicolumn{8}{c}{Localization Setting} &
\multirow[c]{3}{*}{Avg.} \\
\cmidrule(lr){3-10}
& & \multicolumn{2}{c}{SS} & \multicolumn{2}{c}{SM} & \multicolumn{2}{c}{MS} & \multicolumn{2}{c}{MM} & \\
\cmidrule(lr){3-4}\cmidrule(lr){5-6}\cmidrule(lr){7-8}\cmidrule(lr){9-10}
& & \multicolumn{2}{c}{\scenariohead{Circle}} & \scenariohead{Tunnel-Drive} & \scenariohead{Tunnel-Fly} & \shortstack{Random w/o\\Bearing} & \shortstack{Random w/\\Bearing} & \shortstack{Planar w/o\\Bearing} & \shortstack{Planar w/\\Bearing} & \\
\midrule
& EKF & \multicolumn{2}{c}{$0.871$} & $0.865$ & $0.655$ & $1.209$ & $0.486$ & $2.301$ & $0.244$ & $0.947$ \\
& Annealed RM-PF & \multicolumn{2}{c}{$0.611$} & $0.648$ & $1.063$ & $2.491$ & $0.939$ & $0.671$ & $0.211$ & $0.948$ \\
& PGO & \multicolumn{2}{c}{$0.760$} & $0.195$ & $1.368$ & $2.093$ & $0.525$ & $0.822$ & $0.142$ & $0.844$ \\
\multirow[c]{-4}{*}{\initlabel{GT}} & AnyAmber & \multicolumn{2}{c}{$0.268$} & $0.156$ & $0.106$ & $2.107$ & $0.629$ & $0.238$ & $0.264$ & $0.538$ \\
\midrule
\cellcolor{blue!6} & EKF & \multicolumn{2}{c}{\rmsestat{1.005}{0.159}} & \rmsestat{1.005}{0.189} & \rmsestat{1.013}{0.586} & \secondrmse{1.764}{0.198} & \secondrmse{0.515}{0.014} & \rmsestat{1.541}{0.705} & \rmsestat{0.619}{0.341} & $1.066$ \\
\cellcolor{blue!6} & Annealed RM-PF & \multicolumn{2}{c}{\rmsestat{1.265}{0.695}} & \rmsestat{0.655}{0.023} & \rmsestat{1.061}{0.012} & \rmsestat{2.441}{0.324} & \rmsestat{0.881}{0.010} & \rmsestat{0.801}{0.092} & \secondrmse{0.212}{0.004} & $1.045$ \\
\cellcolor{blue!6} & PGO & \multicolumn{2}{c}{\rmsestat{1.196}{0.443}} & \rmsestat{2.093}{0.451} & \rmsestat{2.147}{0.931} & \rmsestat{2.423}{0.134} & \rmsestat{0.563}{0.029} & \rmsestat{2.049}{1.197} & \rmsestat{1.040}{1.035} & $1.644$ \\
\cellcolor{blue!6}\multirow[c]{-4}{*}{\initstack{Noisy}{Small}} & AnyAmber & \multicolumn{2}{c}{\bestrmse{0.268}{0.000}} & \secondrmse{0.156}{0.000} & \secondrmse{0.189}{0.137} & \rmsestat{2.186}{0.200} & \rmsestat{0.626}{0.004} & \secondrmse{0.238}{0.000} & \rmsestat{0.264}{0.000} & \secondscalar{0.561} \\
\midrule
\cellcolor{blue!12} & EKF & \multicolumn{2}{c}{\rmsestat{1.189}{0.128}} & \rmsestat{0.906}{0.094} & \rmsestat{0.907}{0.476} & \rmsestat{10.111}{1.682} & \rmsestat{8.956}{1.148} & \rmsestat{2.301}{0.286} & \rmsestat{1.490}{0.556} & $3.694$ \\
\cellcolor{blue!12} & Annealed RM-PF & \multicolumn{2}{c}{\rmsestat{2.297}{0.067}} & \rmsestat{0.673}{0.020} & \rmsestat{1.058}{0.011} & \rmsestat{12.146}{1.732} & \rmsestat{6.356}{2.964} & \rmsestat{1.912}{0.489} & \rmsestat{0.217}{0.008} & $3.523$ \\
\cellcolor{blue!12} & PGO & \multicolumn{2}{c}{\rmsestat{1.881}{0.374}} & \rmsestat{2.747}{0.672} & \rmsestat{3.078}{0.331} & \rmsestat{12.209}{0.978} & \rmsestat{11.592}{1.450} & \rmsestat{4.162}{0.307} & \rmsestat{3.307}{0.580} & $5.568$ \\
\cellcolor{blue!12}\multirow[c]{-4}{*}{\initstack{Noisy}{Large}} & AnyAmber & \multicolumn{2}{c}{\bestrmse{0.268}{0.000}} & \secondrmse{0.156}{0.000} & \rmsestat{0.297}{0.174} & \rmsestat{8.925}{1.502} & \rmsestat{5.172}{1.091} & \rmsestat{1.135}{0.819} & \rmsestat{0.301}{0.049} & $2.322$ \\
\midrule
\cellcolor{blue!18} & DnDFilter-EGAT & \multicolumn{2}{c}{\rmsestat{1.058}{0.042}} & \rmsestat{2.474}{0.106} & \rmsestat{2.549}{0.102} & \rmsestat{15.978}{0.058} & \rmsestat{17.666}{0.267} & \rmsestat{5.420}{0.074} & \rmsestat{5.725}{0.075} & $7.267$ \\
\cellcolor{blue!18} & DiffPF-EGAT & \multicolumn{2}{c}{\rmsestat{0.582}{0.010}} & \rmsestat{2.973}{0.055} & \rmsestat{2.211}{0.022} & \rmsestat{13.101}{0.115} & \rmsestat{11.640}{0.123} & \rmsestat{2.158}{0.034} & \rmsestat{2.770}{0.064} & $5.062$ \\
\cellcolor{blue!18}\multirow[c]{-3}{*}{\initlabel{None}} & \textbf{AnyAmber++} & \multicolumn{2}{c}{\secondrmse{0.269}{0.020}} & \bestrmse{0.135}{0.002} & \bestrmse{0.111}{0.006} & \bestrmse{1.326}{0.013} & \bestrmse{0.348}{0.009} & \bestrmse{0.227}{0.002} & \bestrmse{0.095}{0.004} & \bestscalar{0.359} \\
\bottomrule
\noalign{\vskip 0.8em}
\multicolumn{11}{c}{\textbf{(b) Rotation RMSE (deg)}}\\[2pt]
\toprule
\multirow[c]{3}{*}{\initlabel{Init.}} &
\multirow[c]{3}{*}{Method} &
\multicolumn{8}{c}{Localization Setting} &
\multirow[c]{3}{*}{Avg.} \\
\cmidrule(lr){3-10}
& & \multicolumn{2}{c}{SS} & \multicolumn{2}{c}{SM} & \multicolumn{2}{c}{MS} & \multicolumn{2}{c}{MM} & \\
\cmidrule(lr){3-4}\cmidrule(lr){5-6}\cmidrule(lr){7-8}\cmidrule(lr){9-10}
& & \multicolumn{2}{c}{\scenariohead{Circle}} & \scenariohead{Tunnel-Drive} & \scenariohead{Tunnel-Fly} & \shortstack{Random w/o\\Bearing} & \shortstack{Random w/\\Bearing} & \shortstack{Planar w/o\\Bearing} & \shortstack{Planar w/\\Bearing} & \\
\midrule
& EKF & \multicolumn{2}{c}{---} & $5.21$ & $4.76$ & $7.94$ & $4.26$ & $14.69$ & $7.46$ & $7.39$ \\
& Annealed RM-PF & \multicolumn{2}{c}{---} & $3.38$ & $4.06$ & $19.69$ & $7.65$ & $13.91$ & $5.85$ & $9.09$ \\
& PGO & \multicolumn{2}{c}{---} & $4.21$ & $7.44$ & $8.64$ & $3.70$ & $14.83$ & $2.92$ & $6.96$ \\
\multirow[c]{-4}{*}{\initlabel{GT}} & AnyAmber & \multicolumn{2}{c}{---} & $26.99$ & $11.86$ & $15.90$ & $4.38$ & $5.07$ & $5.05$ & $11.54$ \\
\midrule
\cellcolor{blue!6} & EKF & \multicolumn{2}{c}{---} & \rmsestat{14.33}{5.64} & \rmsestat{9.68}{4.37} & \rmsestat{14.34}{2.49} & \rmsestat{4.77}{0.24} & \rmsestat{24.42}{9.87} & \rmsestat{18.10}{12.10} & $14.27$ \\
\cellcolor{blue!6} & Annealed RM-PF & \multicolumn{2}{c}{---} & \rmsestat{5.35}{2.70} & \rmsestat{4.75}{2.23} & \rmsestat{18.63}{2.53} & \rmsestat{7.76}{0.29} & \rmsestat{17.24}{1.57} & \rmsestat{6.72}{0.56} & \secondscalar{10.08} \\
\cellcolor{blue!6} & PGO & \multicolumn{2}{c}{---} & \rmsestat{35.40}{21.79} & \rmsestat{33.66}{20.62} & \secondrmse{13.91}{1.92} & \secondrmse{4.05}{0.22} & \rmsestat{60.24}{46.82} & \rmsestat{34.61}{35.70} & $30.31$ \\
\cellcolor{blue!6}\multirow[c]{-4}{*}{\initstack{Noisy}{Small}} & AnyAmber & \multicolumn{2}{c}{---} & \rmsestat{26.99}{0.00} & \rmsestat{13.18}{2.03} & \rmsestat{17.19}{3.58} & \rmsestat{4.36}{0.04} & \bestrmse{5.07}{0.00} & \rmsestat{5.05}{0.00} & $11.97$ \\
\midrule
\cellcolor{blue!12} & EKF & \multicolumn{2}{c}{---} & \rmsestat{53.60}{22.68} & \rmsestat{41.45}{16.92} & \rmsestat{108.90}{16.53} & \rmsestat{99.93}{13.41} & \rmsestat{57.71}{5.97} & \rmsestat{51.88}{12.00} & $68.91$ \\
\cellcolor{blue!12} & Annealed RM-PF & \multicolumn{2}{c}{---} & \secondrmse{4.45}{1.36} & \secondrmse{4.71}{1.35} & \rmsestat{122.32}{11.94} & \rmsestat{73.31}{35.27} & \rmsestat{50.43}{7.92} & \rmsestat{9.01}{3.86} & $44.04$ \\
\cellcolor{blue!12} & PGO & \multicolumn{2}{c}{---} & \rmsestat{133.24}{45.66} & \rmsestat{130.02}{49.08} & \rmsestat{125.74}{5.26} & \rmsestat{119.96}{12.55} & \rmsestat{129.51}{6.53} & \rmsestat{98.49}{21.85} & $122.83$ \\
\cellcolor{blue!12}\multirow[c]{-4}{*}{\initstack{Noisy}{Large}} & AnyAmber & \multicolumn{2}{c}{---} & \rmsestat{26.99}{0.00} & \rmsestat{13.03}{1.07} & \rmsestat{93.12}{17.35} & \rmsestat{65.57}{16.01} & \rmsestat{8.22}{2.88} & \secondrmse{5.04}{0.05} & $35.33$ \\
\midrule
\cellcolor{blue!18} & DnDFilter-EGAT & \multicolumn{2}{c}{---} & \rmsestat{122.83}{1.16} & \rmsestat{123.85}{2.18} & \rmsestat{126.55}{0.67} & \rmsestat{126.50}{0.73} & \rmsestat{127.42}{0.73} & \rmsestat{127.65}{0.80} & $125.80$ \\
\cellcolor{blue!18} & DiffPF-EGAT & \multicolumn{2}{c}{---} & \rmsestat{108.93}{2.49} & \rmsestat{112.08}{1.33} & \rmsestat{115.58}{1.47} & \rmsestat{109.75}{1.39} & \rmsestat{105.76}{1.29} & \rmsestat{131.08}{0.82} & $113.86$ \\
\cellcolor{blue!18}\multirow[c]{-3}{*}{\initlabel{None}} & \textbf{AnyAmber++} & \multicolumn{2}{c}{---} & \bestrmse{3.03}{0.01} & \bestrmse{2.06}{0.01} & \bestrmse{12.87}{0.33} & \bestrmse{3.95}{0.63} & \secondrmse{5.30}{0.30} & \bestrmse{1.58}{0.05} & \bestscalar{4.80} \\
\bottomrule
\end{tabular}
\par\smallskip
\begin{minipage}{\textwidth}
\normalfont\footnotesize\raggedright
SS/SM: single-robot settings with one/multiple tags; MS/MM: corresponding multi-robot settings. Non-GT per-setting results report mean $\pm$ standard deviation over five runs. Boldface and underlining mark the lowest and second-lowest non-GT column means.
\end{minipage}
\end{table*}

\subsection{Comparison with Online Estimators}
\label{sec:online_estimator_comparison}

Table~\ref{tab:main_localization_accuracy} compares online localization accuracy across simulated and real-world single- and multi-robot scenes with single or multiple tags, including multi-robot settings with and without anonymous bearings (Sec.~\ref{sec:experimental_settings}).

\subsubsection{Multi-task localization capability}
\begin{figure*}[!t]
\centering
\subfloat[Single-robot localization.]{%
    \includegraphics[width=\textwidth]{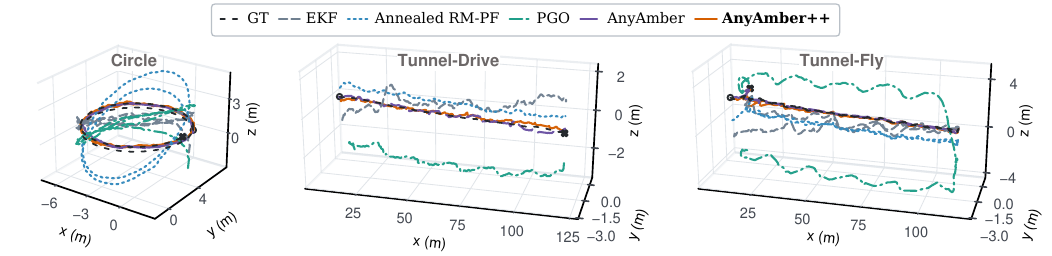}%
    \label{fig:traj_single}}
\\[0.6em]
\subfloat[Multi-robot localization.]{%
    \includegraphics[width=\textwidth]{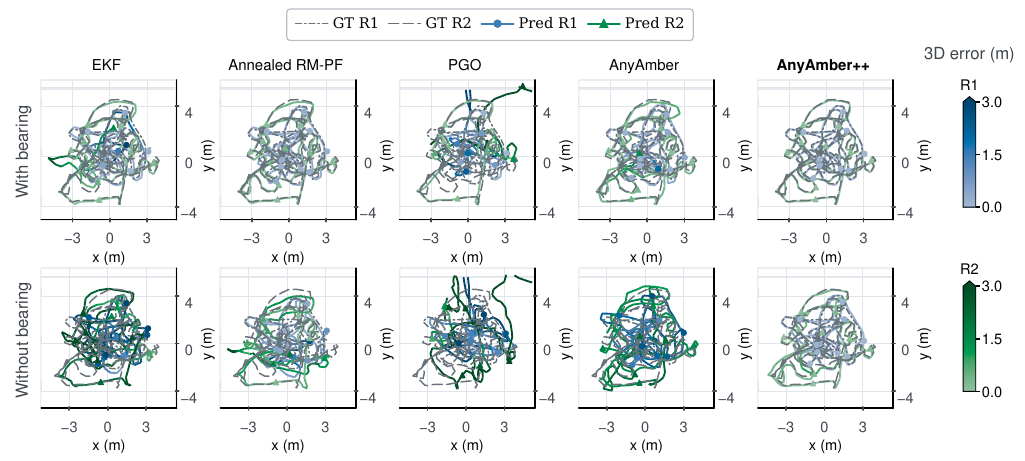}%
    \label{fig:traj_multi}}
\caption{Representative localization trajectories. (a) Single-robot estimates. (b) Multi-robot estimates with and without anonymous bearings.}
\label{fig:representative_trajectories}
\end{figure*}

The unified graph encodes task differences through node roles and measurement relations, preserving common geometric structure across absolute and relative localization. This shared structure supports joint pre-training and adaptation to new scenes with limited supervision.
Following joint pre-training, AnyAmber++ is fine-tuned on only one trajectory from each target scene, all unseen during pre-training. It achieves the lowest cross-task average position and rotation RMSE among all compared methods, including baselines initialized at the ground-truth pose. The trajectories in Fig.~\ref{fig:representative_trajectories} show close agreement with ground truth across single-robot and multi-robot examples.

\subsubsection{Prior-free localization}
AnyAmber++ uses temporal evidence to constrain pose configurations left ambiguous by single-frame measurements. In range-only multi-robot localization with one tag per robot, it reduces position and rotation RMSE by approximately $85\%$ and $86\%$ relative to randomly initialized AnyAmber.

Among diffusion-based methods, DnDFilter-EGAT and DiffPF-EGAT propagate historical information through a single state estimate and a particle population, respectively. AnyAmber++ retains this information in recurrent context to condition newly generated pose hypotheses. It achieves lower localization errors than both diffusion baselines with one joint-state sample per update.

\subsubsection{Anonymous bearing association}
Association and pose recovery are coupled because each correspondence determines which robot a bearing constrains. Incorrect matches can therefore reinforce pose errors when association depends on unreliable estimates.

In Table~\ref{tab:main_localization_accuracy}, adding anonymous bearings reduces AnyAmber++'s position and rotation RMSE by approximately $58\%$ and $70\%$ for multi-tag teams without an external pose prior. Under random initialization, AnyAmber and the classical estimators retain large errors for single-tag teams even with bearings. DiffPF-EGAT also loses accuracy when bearings are added for multi-tag teams.

AnyAmber++ addresses this coupling through shared graph features conditioned on recurrent context, jointly predicting poses and associations. Accumulated range and motion evidence can thus inform correspondence estimation alongside pose recovery, providing a basis for exploiting anonymous bearings without reliable pose initialization.

\subsection{Comparison with Anonymous-Bearing Batch Solver}
\label{sec:anonymous_bearing_benchmark}

Beyond online estimators, we compare AnyAmber++ with the SDP method of Wang \emph{et al.}~\cite{wang_certifiable_mutual} for joint estimation of relative poses and anonymous bearing associations. We evaluate final-frame pose errors across $48$ configurations comprising $3$--$5$ robots, $10$--$40$ frames, and $4$ bearing-noise levels.

\begin{figure}[!t]
\centering
\includegraphics[width=\columnwidth]{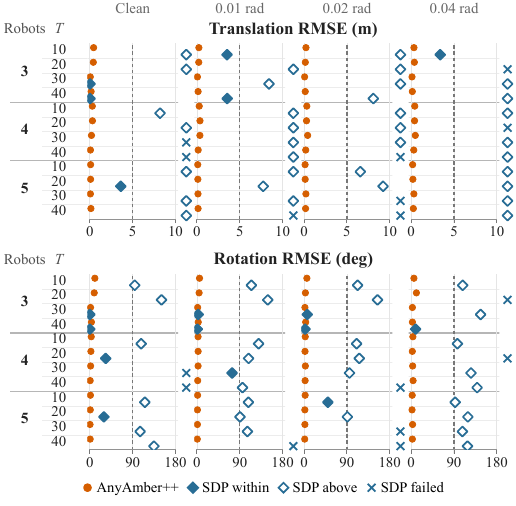}
\caption{Final-frame pose RMSE by robot count, sequence length $T$, and bearing-noise standard deviation (clean: $0$~rad). Circles denote AnyAmber++. SDP diamonds are filled when the plotted metric meets its dashed threshold ($5$~m or $90^\circ$) and open otherwise. Crosses denote solver failures.}
\label{fig:sdp_final_pose_noise_grouped}
\end{figure}

\begin{figure}[!t]
\centering
\includegraphics[width=\columnwidth]{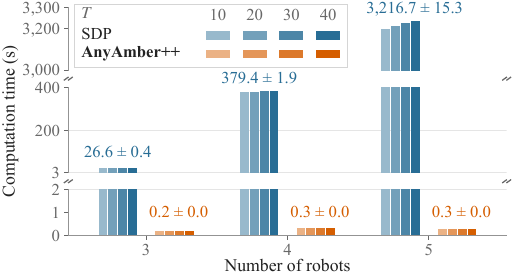}
\caption{Runtime versus robot count. Light-to-dark bars correspond to $T=10,20,30,40$ frames. Annotations report mean $\pm$ population standard deviation across these four settings.}
\label{fig:sdp_runtime}
\end{figure}

\subsubsection{Pose recovery under noisy anonymous bearings}
In the longer, noise-free $3$-robot sequences, both methods achieve low position errors (Fig.~\ref{fig:sdp_final_pose_noise_grouped}). Under bearing perturbations, SDP position errors increase markedly in these sequences. AnyAmber++ maintains submeter position RMSE across all $48$ configurations spanning team size, sequence length, and bearing noise. SDP meets both error thresholds ($5$~m and $90^\circ$) in $4$ cases, exceeds at least one in $36$, and returns no estimate in $8$. This contrast highlights the robustness of the complete AnyAmber++ multisensor system under noisy anonymous bearings.

\subsubsection{Computational cost}
Joint batch optimization couples pose recovery and bearing association over the available sequence. AnyAmber++ conditions each update on a short observation window and recurrent context, retaining historical evidence without reprocessing the full sequence. Fig.~\ref{fig:sdp_runtime} shows a sharp increase in SDP batch-solve time as the team grows. AnyAmber++ maintains subsecond mean latency per online update across all tested team sizes and sequence lengths, supporting low-latency online localization as the number of robots increases.

\subsection{Ablation Studies}
\label{sec:ablation_studies}

\subsubsection{Recurrent memory and observation window}
\label{sec:latent_memory_ablation}
To distinguish the contributions of recent observations and persistent history, we independently train four models on the same three-robot dataset, combining single-frame or five-frame windows with memory off or on. We evaluate them zero-shot on nine simulated trajectories spanning three motion patterns, with three robots carrying one tag each and anonymous bearings available. All comparisons use network-only inference without GGS. Memory-off models reset recurrent context before every update during both training and inference.

\begin{figure}[!t]
\centering
\includegraphics[width=\columnwidth]{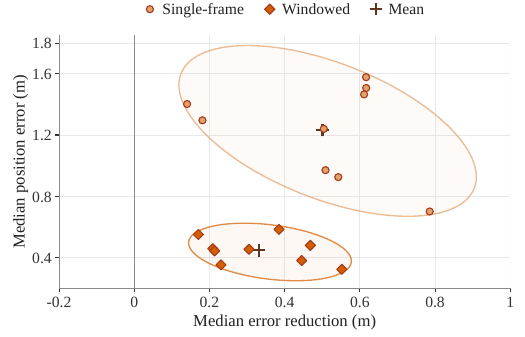}
\caption{Memory and observation-window ablation. Each point represents one trajectory, with circles for single-frame and diamonds for windowed models. Axes show memory-on median 3-D position error (vertical) and the corresponding memory-off minus memory-on difference (horizontal). Positive horizontal values indicate error reduction with memory enabled. Crosses mark group mean coordinates.}
\label{fig:memory_base_tag}
\end{figure}

\textbf{Recurrent memory.} Recurrent context preserves evidence beyond the current observation window, conditioning subsequent pose hypotheses on accumulated measurements. In Fig.~\ref{fig:memory_base_tag}, memory reduces median position error on every trajectory under both observation horizons, including when multi-frame observations are already available.

\textbf{Short observation window.} A short window jointly encodes recent range and bearing measurements with inter-frame odometry, allowing local motion consistency to constrain pose hypotheses. With memory enabled, windowed models attain lower median errors than single-frame models across the evaluated trajectories, showing that recent geometric constraints complement recurrent context.

\subsubsection{Geometry-guided sampling}
\label{sec:geometry_guidance_ablation}
Table~\ref{tab:ggs_constraint_ablation} compares five variants of the geometric refinement in~\eqref{eq:geometry_energy}, using the same trained model and evaluation sequences. GGS Off disables inference-time refinement, and each \emph{w/o} variant removes only the specified residual while retaining all measurement inputs. Single-robot settings have no bearing residual.

Full GGS reduces average position and rotation RMSE by approximately $59\%$ and $53\%$ relative to unguided sampling. Range and bearing residuals enforce distance consistency and constrain ambiguous configurations, respectively. Removing either increases both errors, with bearing refinement particularly beneficial for single-tag teams.
Odometry couples poses across the window. Removing its residual slightly lowers average position error but increases rotation error, especially for single-tag teams. Full GGS achieves the lowest average rotation error with near-minimum average position error.

\begin{table}[!t]
\caption{Geometry-guided sampling ablation}
\label{tab:ggs_constraint_ablation}
\centering
\footnotesize
\renewcommand{\arraystretch}{1.08}
\setlength{\tabcolsep}{1pt}
\textbf{(a) Position RMSE (m)}\par
\vspace{2pt}
\begin{tabular*}{\columnwidth}{@{\extracolsep{\fill}}lcccccc@{}}
\toprule
\multirow[c]{2}{*}{GGS} & \multicolumn{5}{c}{Localization Setting} & \multirow[c]{2}{*}{Avg.} \\
\cmidrule(lr){2-6}
 & SS & SM-D & SM-F & MS & MM & \\
\midrule
GGS Off & $0.3826$ & $0.5886$ & $0.2048$ & $1.0785$ & $0.1267$ & $0.4762$ \\
w/o Range & $0.3766$ & $0.5632$ & $0.2141$ & $0.4751$ & $0.0974$ & $0.3453$ \\
w/o Bearing & $0.2419$ & $0.1352$ & $0.1240$ & $0.9146$ & $0.0918$ & $0.3015$ \\
w/o Odometry & $0.2425$ & $0.1345$ & $0.1236$ & $0.3730$ & $0.0908$ & $\mathbf{0.1929}$ \\
Full GGS & $0.2419$ & $0.1352$ & $0.1240$ & $0.3857$ & $0.0909$ & $\underline{0.1955}$ \\
\bottomrule
\end{tabular*}

\vspace{0.8em}
\textbf{(b) Rotation RMSE (deg)}\par
\vspace{2pt}
\begin{tabular*}{\columnwidth}{@{\extracolsep{\fill}}lccccc@{}}
\toprule
\multirow[c]{2}{*}{GGS} & \multicolumn{4}{c}{Localization Setting} & \multirow[c]{2}{*}{Avg.} \\
\cmidrule(lr){2-5}
 & SM-D & SM-F & MS & MM & \\
\midrule
GGS Off & $7.598$ & $5.923$ & $14.579$ & $5.686$ & $8.446$ \\
w/o Range & $6.389$ & $5.398$ & $9.741$ & $1.995$ & $5.881$ \\
w/o Bearing & $3.048$ & $2.042$ & $12.585$ & $1.552$ & $\underline{4.807}$ \\
w/o Odometry & $3.050$ & $2.047$ & $14.148$ & $1.524$ & $5.192$ \\
Full GGS & $3.048$ & $2.042$ & $9.321$ & $1.525$ & $\mathbf{3.984}$ \\
\bottomrule
\end{tabular*}
\par\smallskip
\begin{minipage}{\columnwidth}
\normalfont\footnotesize\raggedright
SM-D and SM-F denote Tunnel-Drive and Tunnel-Fly. MS and MM use the bearing-enabled Random and Planar scenes, respectively.
\end{minipage}
\end{table}

\subsection{Context-Prior Variants}
\label{sec:context_prior_variants}

We compare the default task-driven objective with temporal smoothness and odometry prediction in~\eqref{eq:context_regularization}, keeping the GRU, state and association supervision, and joint pre-training data unchanged. Zero-shot evaluation uses 576 segments, comprising 522 single-robot and 54 multi-robot segments. Table~\ref{tab:context_prior_variants} reports mean per-segment position RMSE in meters.

\begin{table}[!t]
\caption{Context-prior comparison.}
\label{tab:context_prior_variants}
\centering
\footnotesize
\renewcommand{\arraystretch}{1.08}
\setlength{\tabcolsep}{3.8pt}
\begin{tabular}{@{}lccc@{}}
\toprule
Auxiliary objective & Single-robot (522) & Multi-robot (54) & Overall (576) \\
\midrule
None (default) & $\mathbf{0.881}$ & $\mathbf{1.093}$ & $\mathbf{0.901}$ \\
Temporal smoothness & $1.011$ & $1.259$ & $1.035$ \\
Odometry prediction & $0.906$ & $1.362$ & $0.949$ \\
\bottomrule
\end{tabular}
\end{table}

The default achieves the lowest mean RMSE in both robot groups and overall, supporting context learning through the localization objectives.

\subsection{Zero-shot Localization and Data-Efficient Adaptation}
\label{sec:adaptation_data_efficiency}

\begin{figure}[!t]
\centering
\includegraphics[width=\columnwidth]{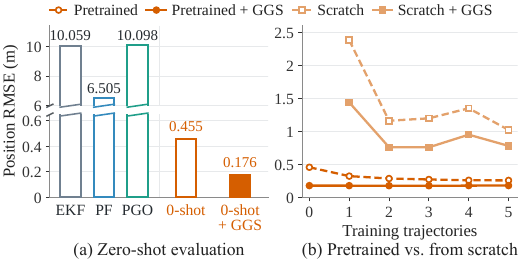}
\caption{Zero-shot localization and adaptation data efficiency. (a) Comparison without fine-tuning. (b) Pretrained and from-scratch models with increasing target-scene training data, evaluated with and without geometric guidance.}
\label{fig:adaptation_data_efficiency}
\end{figure}

Joint pre-training establishes localization capability before target-scene fine-tuning. On the independent simulated multi-robot test trajectory with anonymous bearings, Fig.~\ref{fig:adaptation_data_efficiency}(a) shows that the unguided pretrained model already achieves sub-meter position accuracy without external pose initialization. Its advantage over the randomly initialized classical estimators supports zero-shot deployment of the unified estimator.

In Fig.~\ref{fig:adaptation_data_efficiency}(b), adaptation with one trajectory outperforms from-scratch training with five trajectories ($0.321$ versus $1.022$~m without guidance). The separation between the two curves across training budgets indicates that joint pre-training reduces the data demand of scene-specific fine-tuning.

With geometric guidance, the pretrained model already achieves low position error without target-scene adaptation. Joint pre-training and geometric guidance thus support localization with limited target-scene data.

\subsection{Zero-shot Closed-loop Control}
\label{sec:zero_shot_closed_loop}

\begin{figure}[!t]
\centering
\includegraphics[width=\columnwidth]{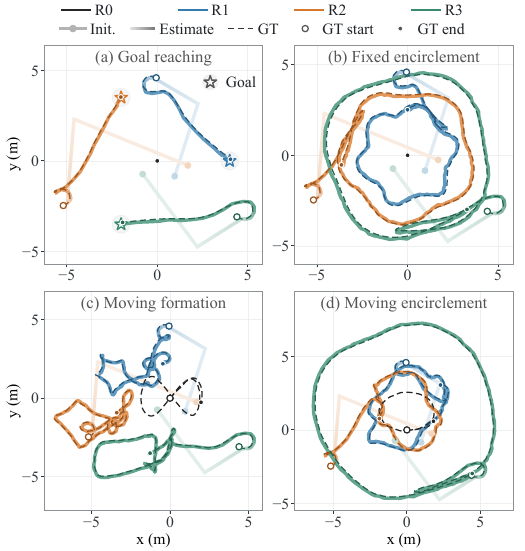}
\caption{Zero-shot closed-loop control in simulation. (a) Goal reaching. (b) Fixed encirclement. (c) Moving formation. (d) Moving encirclement. Solid and dashed curves show estimated and executed trajectories from the same runs. The gradient encodes time only, saturating at $10$~s. Init.\ markers and connectors link diffusion noise to the first estimate at a fixed physical time.}
\label{fig:closed_loop_four_tasks}
\end{figure}

We evaluate zero-shot closed-loop control with a unified pretrained estimator in four simulated planar tasks (Fig.~\ref{fig:closed_loop_four_tasks}). Four two-tag robots start in independent odometry frames with unknown relative poses. The estimator fuses inter-robot ranges, anonymous bearings, and local odometry to estimate position and yaw in the reference robot's frame, providing feedback for the three followers.

During the first $10$~s, followers execute phase-shifted translation and yaw motion to provide excitation for localization. As exploration subsides, control gradually transitions to proportional position feedback using estimated relative poses, with motion feedforward for dynamic tasks.

In \textit{goal reaching}, all three followers reach and remain within their assigned goal regions using recovered relative poses. \textit{Fixed encirclement} sustains circulation around a stationary reference with varying radii and asymmetric spacing. In \textit{moving formation}, the followers track a changing relative formation as the reference moves. \textit{Moving encirclement} combines reference tracking with circulation. Across the four tasks, estimated paths follow the spatial structure of the executed trajectories, illustrating goal regulation and sustained cooperative control with one pretrained estimator and no task-specific fine-tuning.

\subsection{Failure Analysis and Recovery}
\label{sec:failure_recovery}

\begin{figure}[!t]
\centering
\includegraphics[width=\columnwidth]{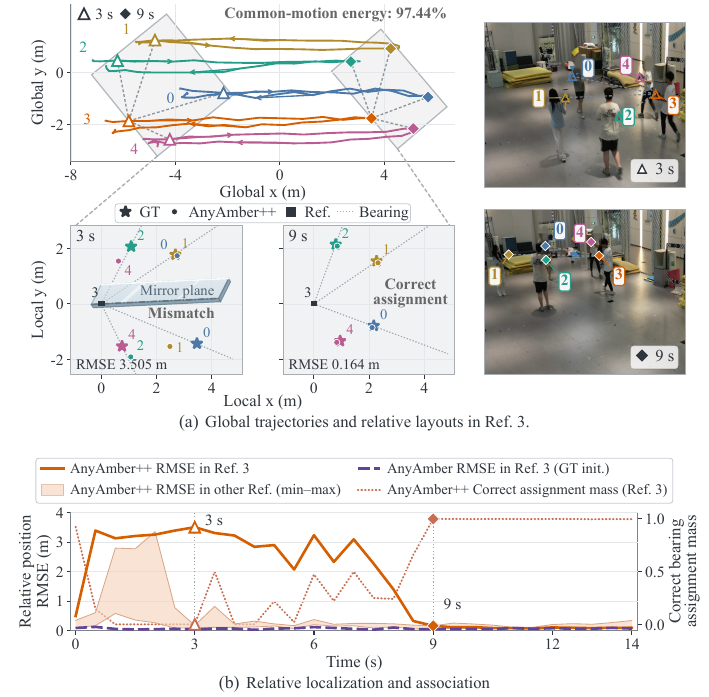}
\caption{Failure and recovery in a five-robot real-world scene. (a) Global trajectories, with XY snapshots in robot 3's frame at $3$ and $9$~s. The mirror indicates approximate XY reflection. (b) Relative-position RMSE over the other four robots in robot 3's frame and mean correct bearing-assignment mass, including correct rejection when a target has no available bearing. AnyAmber uses ground-truth pose initialization.}
\label{fig:failure_recovery}
\end{figure}

Fig.~\ref{fig:failure_recovery} examines a prolonged prior-free recovery transient in a real-world sequence of five single-tag robots. Their predominantly shared motion produces substantial global displacement with limited relative geometric variation, providing little new evidence to distinguish competing pose hypotheses.

At approximately $3$~s, the estimates in reference robot 3's frame form an approximately reflected XY layout, accompanied by dominant bearing-assignment swaps between robots 0/1 and 2/4. Limited geometric variation under predominantly shared motion may sustain these coupled pose and association errors, with a 3-D position RMSE of $3.505$~m at this snapshot.

Recurrent context carries accumulated temporal evidence into subsequent pose and association inference, allowing earlier hypotheses to be revised as new observations become available. At $9$~s, correct-assignment mass rises sharply and position RMSE falls to $0.164$~m (Fig.~\ref{fig:failure_recovery}(b)). Subsequent estimates remain close to ground truth. This case illustrates recovery from persistent pose and association errors after a prolonged transient under predominantly shared motion with limited relative geometric variation.

\section{Conclusion}
AnyAmber++ retains historical evidence in a recurrent context to condition diffusion-based pose generation from noise. Its typed temporal graph provides a shared representation for absolute and relative localization across robot and tag configurations. Experiments demonstrate complementary benefits from recent geometric constraints and persistent memory. Joint pose and bearing-association inference enables anonymous observations to contribute to prior-free recovery, and joint pre-training supports adaptation with limited scene data. The main benchmark establishes the lowest cross-task average localization errors, and zero-shot simulations extend the pretrained estimator to cooperative closed-loop control.

The failure case shows that limited relative motion can prolong pose and association ambiguity. This motivates coupling estimation with active motion selection to obtain more informative observations and accelerate recovery.

\bibliographystyle{IEEEtran}
\bibliography{Mybib}

\end{document}